\documentclass[10pt,twocolumn]{article}

\usepackage[utf8]{inputenc}
\usepackage[T1]{fontenc}

\usepackage{times}
\usepackage{microtype}

\usepackage[
  letterpaper,
  left=0.75in,
  right=0.75in,
  top=1in,
  bottom=1in
]{geometry}

\usepackage[round]{natbib}
\usepackage{xcolor}
\usepackage{url}
\usepackage{float}
\usepackage[hidelinks]{hyperref}
\usepackage{xurl}

\usepackage{array}

\usepackage{algpseudocode}  %
\usepackage[parfill]{parskip}
\usepackage{amsmath}        %
 \usepackage{amsthm}
\usepackage{amssymb}
\usepackage{mathrsfs}
\usepackage{cleveref}
\usepackage{bbm}
\usepackage{thmtools}
\usepackage{thm-restate}

\usepackage{graphicx}

\usepackage{times}
\usepackage{algorithm}
\usepackage{fancyhdr}

\newcommand{\R}{{\mathbb R}}

\newcommand{\E}{\mathbb{E}}

\renewcommand{\l}{{\boldsymbol l}}

\newtheorem{lemma}{Lemma}
\newtheorem{proposition}{Proposition}
\newtheorem{corollary}{Corollary}

\usepackage[all]{hypcap}

\AtBeginDocument{%
  \setlength{\parindent}{0pt}%
  \setlength{\parskip}{0.5em plus 0.1em minus 0.1em}%
}

\ExplSyntaxOn
\cs_new_protected:Npn \arxiv_pdf_string:Nn #1#2
  {
    \tl_set:Nn \l_tmpa_tl {#2}
    \tl_replace_all:Nnn \l_tmpa_tl {$n$-grams} {n-grams}
    \exp_args:NNV \arxiv_saved_pdf_string:Nn #1 \l_tmpa_tl
  }
\AddToHook{file/appendix_figures.tex/before}{
  \cs_set_eq:NN \arxiv_saved_pdf_string:Nn \pdfstringdef
  \cs_set_eq:NN \pdfstringdef \arxiv_pdf_string:Nn
}
\AddToHook{file/appendix_figures.tex/after}{
  \cs_set_eq:NN \pdfstringdef \arxiv_saved_pdf_string:Nn
}
\ExplSyntaxOff

\newcommand{\arxivPair}[2][]{%
  \def\arxivKey{#2}\def\arxivTarget{fig3_5_recovered1}%
  \ifx\arxivKey\arxivTarget
    \arxivOriginalPair[.785\linewidth]{#2}%
  \else
    \arxivOriginalPair[#1]{#2}%
  \fi}
\AddToHook{env/figure/begin}{%
  \ifdefined\appfigpair
    \let\arxivOriginalPair\appfigpair
    \let\appfigpair\arxivPair
  \fi}

\AddToHook{file/appendix_experiments.tex/before}{%
  \AddToHookNext{env/table/begin}{%
    \addtolength{\belowcaptionskip}{8.835pt}%
    \setlength{\tabcolsep}{5.95pt}}}

\newcommand{\arxivPaperTitle}{Adaptive Diversity-Based Allocation for Reasoning}
\title{\arxivPaperTitle}

\author{%
  Aniket Wagde\textsuperscript{1}%
  \thanks{Corresponding author.
    Email: \href{mailto:awagde2@uic.edu}
    {\texttt{awagde2@uic.edu}}}
  \qquad
  Aadirupa Saha\textsuperscript{1}%
  \thanks{Email: \href{mailto:aadirupa@uic.edu}
    {\texttt{aadirupa@uic.edu}}}
  \qquad
  Branislav Kveton\textsuperscript{2}
  \\[0.5em]
  {\normalsize
    \textsuperscript{1}Department of Computer Science,
    University of Illinois Chicago}
  \\
  {\normalsize
    \textsuperscript{2}Adobe Research}
}

\date{}

\hypersetup{
  pdftitle={\arxivPaperTitle},
  pdfauthor={Aniket Wagde, Aadirupa Saha, Branislav Kveton},
  pdfkeywords={Large Language Models, Reasoning, Test-Time Compute,
    Adaptive Allocation, Neyman Allocation, Multi-Armed Bandits,
    Chain-of-Thought Reasoning, Multi-Chain Reasoning, Adaptive Sampling,
    Reasoning Path Diversity, Reasoning Embeddings}
}

\begin{document}

\maketitle

\begin{abstract}
    Chain of thought reasoning (CoT) and multi-chain reasoning (MCR) are advanced prompting techniques where the LLM responds conditioned on reasoning paths. More reasoning paths increase the quality of responses but also increase the computational cost, due to both generating and utilizing them. In this work, we study the problem of adaptive diversity-based allocation for reasoning. The objective is to adaptively allocate reasoning paths to prompts proportionally to the diversity of reasoning for that prompt. One challenge is that the diversity is unknown in advance. Another challenge is that while many diversity metrics for text exist, it is unclear how to adaptively optimize them. We address both challenges by making a connection to the multi-armed bandit literature and devising an adaptive solution based on Neyman allocation applied to reasoning embeddings. We evaluate our approach on $10$ reasoning problems and $2$ large language models, and show that our adaptive diversity-based allocation automatically allocates more reasoning to prompts that require more diverse reasoning, as measured by many common diversity metrics.
\end{abstract}
\section{Introduction}
\label{sec:intro}

Chain of thought reasoning (CoT) is a prompting technique where the large
language model (LLM) generates a reasoning path before its response, and thus
the response is conditioned on the reasoning path
\citep{wei_chain--thought_2022,kojima_large_2022}. The reasoning path is
sampled, and thus the same prompt can have many different reasoning paths.
Advanced prompting techniques use multiple of them. Self-consistency generates
multiple reasoning paths for a prompt and returns the most frequent answer among
them \citep{wang_self-consistency_2023}. Multi-chain reasoning (MCR) generates
multiple reasoning paths for a prompt and then prompts the LLM to respond
conditioned on all of them \citep{yoran_answering_2023}.

More reasoning paths increase the quality of responses. The accuracy of
self-consistency increases with the number of reasoning paths
\citep{wang_self-consistency_2023}, and the fraction of problems that are solved
by at least one sampled response increases with the number of samples
\citep{brown_large_2024}. More reasoning paths also increase the computational
cost, due to both generating and using them, since all reasoning paths in MCR
are a part of the prompt of the LLM that responds
\citep{yoran_answering_2023}. The common practice is to
generate the same number of reasoning paths for all prompts
\citep{wang_self-consistency_2023,yoran_answering_2023}.

In this work, we study the problem of adaptive diversity-based allocation for
reasoning. We are given $N$ prompts and a budget of $B$ reasoning paths, which
is shared by all prompts. The objective is to adaptively allocate more reasoning
paths to prompts with more diverse reasoning. The motivation is that the
diversity of reasoning differs across prompts (\Cref{sec:experiments}), and that
a prompt with similar reasoning paths can be responded to well using fewer reasoning
paths than a prompt with diverse reasoning paths. This is supported by prior
works. \citet{aggarwal_lets_2023} and \citet{li_escape_2024} stop generating
reasoning paths for a prompt when the answers of its reasoning paths agree, and
attain a comparable accuracy to self-consistency with fewer reasoning paths. In
reinforcement learning for reasoning, common methods learn only from prompts
where the sampled responses differ in correctness, and ignore prompts where all
responses receive the same reward \citep{le_no_2026}. Our approach is
complementary to these algorithms. It identifies the prompts with diverse
reasoning at a low cost, which are the prompts where the sampled responses are
the most likely to differ, and thus it can direct the sampling of these
algorithms to the prompts that provide a stronger learning signal.

Adaptive diversity-based allocation has two challenges. One challenge is that the diversity of
reasoning for a prompt is unknown in advance. It can only be estimated from the
reasoning paths for that prompt, which are the reasoning paths that we allocate.
Another challenge is that while many diversity metrics for text exist, it is
unclear how to adaptively optimize them. Examples of these metrics are the BLEU
score between pairs of texts \citep{papineni_bleu_2002}, Self-BLEU for diversity in a single text sample \citep{zhu_texygen_2018}, the
fraction of distinct $n$-grams \citep{li_diversity-promoting_2016}, and the
similarity of text embeddings
\citep{reimers_sentence-bert_2019,tevet_evaluating_2021}. These metrics are computed on sets of texts, but they do not directly indicate how many texts to generate for a prompt.

We address both challenges by making a connection to the multi-armed bandit
literature \citep{lattimore_bandit_2020}. We view each prompt as an arm. A pull
of the arm generates one reasoning path for the prompt, and we compute and observe its embedding.
We define the diversity of reasoning for a prompt as the variance of its
reasoning embeddings, which is the trace of their covariance matrix. Under this
definition, a prompt with more diverse reasoning needs more reasoning paths to
estimate its mean embedding with the same error. Therefore, we allocate
reasoning paths to minimize the total squared error of the estimated mean
embeddings of all prompts. This addresses the second challenge, because the
allocation that minimizes this objective is known. It allocates reasoning paths
to each prompt proportionally to the standard deviation of its embeddings, and
it is known as Neyman allocation \citep{neyman_two_1934}. Neyman allocation was
proposed for stratified sampling, where the mean of a population is estimated
from samples of its strata. We do not estimate the mean of a population.
Neyman allocation applies because our objective has the same form as the
variance of a stratified estimator where each prompt is a stratum. To address the
first challenge, we estimate the variances from the reasoning paths generated so
far, and allocate the next reasoning path to the prompt where it approximately
reduces the estimated error the most. Adaptive allocations of this kind have
been studied in multi-armed bandits with scalar observations
\citep{antos_active_2010,carpentier_upper-confidence-bound_2011,carpentier_finite_2011,saha_llm-as-judge_2026},
while we observe embeddings of reasoning paths and do not need any scores.

We evaluate our approach on $10$ reasoning datasets, processed by $2$ LLMs, which gives
$20$ tasks. We compare it to uniform allocation, which allocates the same number of
reasoning paths to all prompts, at the same budget. We show that our adaptive diversity-based
allocation automatically allocates more reasoning paths to prompts with more
diverse reasoning, as measured by diversity metrics that do not use the
embeddings. We report three metrics.
\begin{itemize}
    \item The first metric is the mean BLEU score over all pairs of $100$
        reasoning paths for a prompt, where a lower value means more diverse
        reasoning. Spearman's rank correlation between this metric and the
        number of reasoning paths allocated to the prompt is $-0.50$ on average
        over the $20$ tasks, and it is negative on all of them.
    \item The second metric is the number of distinct unigrams and bigrams in
        the same $100$ reasoning paths, where a higher number means more diverse
        reasoning. Spearman's rank correlation between this metric and the
        number of reasoning paths allocated to the prompt is $0.45$ for unigrams
        and $0.43$ for bigrams on average, and it is positive on all $20$ tasks.
    \item The third metric is the mean BLEU score over all pairs of reasoning
        paths that a method generates for the same prompt. Unlike the first
        metric, it is computed on the reasoning paths that the method generates
        within the budget, and we compare its value for our approach to that for
        uniform allocation. It is $6.9\%$ lower for our approach on average, and
        it is lower in all $10$ runs on all $20$ tasks. Therefore, our approach
        generates less similar reasoning paths than uniform allocation at the
        same budget.
\end{itemize}
We discuss these metrics in more detail in \Cref{sec:experiments}.

Our contributions are as follows. We formulate the problem of adaptive
diversity-based allocation for reasoning, where a fixed budget of reasoning
paths is allocated to prompts, and prompts with more diverse reasoning are
allocated more reasoning paths. We propose an algorithm for this problem, which
views prompts as arms of a multi-armed bandit, observes embeddings of reasoning
paths, and applies Neyman allocation with estimated variances. It uses only the
generated reasoning paths and an embedding model, and it does not need to parse
answers, score responses, or train a model. We evaluate the algorithm on $10$
reasoning problems and $2$ LLMs, and show that it allocates more reasoning
paths to prompts with more diverse reasoning, as measured by BLEU, cosine
similarity of embeddings, and the number of distinct $n$-grams.

\section{Related Work}
\label{sec:related-work}

Our work is related to three lines of work. The first is on reasoning with
multiple reasoning paths. Self-consistency \citep{wang_self-consistency_2023}
takes a majority vote over the answers of the sampled reasoning paths. Universal
self-consistency \citep{chen_universal_2023} prompts the LLM to select the most
consistent response, and MCR \citep{yoran_answering_2023} prompts the LLM to
respond conditioned on all reasoning paths. \citet{brown_large_2024} study how
the fraction of solved problems increases with the number of samples. All of
these works generate the same number of reasoning paths for all prompts. Our work
is complementary. It decides how many reasoning paths are generated for each
prompt, and not how they are utilized.

The second line of work adapts the number of reasoning paths to the prompt.
\citet{aggarwal_lets_2023} and \citet{li_escape_2024} stop generating reasoning
paths for a prompt when the answers of the generated reasoning paths agree.
\citet{wang_make_2024} additionally use an estimate of the difficulty of the
prompt, and \citet{wan_reasoning_2024} also assess the quality of each reasoning
path using a model built on handcrafted features. \citet{damani_learning_2024} train a model that predicts the benefit of
additional computation for a prompt using the internal activations of the LLM, and \citet{snell_scaling_2024} show that
the best use of test-time computation depends on the difficulty of the prompt.
These approaches have three limitations. First, the approaches based on the
agreement of answers need answers that can be extracted and compared, which is
not possible for free-form responses \citep{chen_universal_2023}. They also treat
two reasoning paths with the same answer as identical, even when their reasoning
differs. Second, many of the approaches either rely on LLMs which can be uncertain and expensive or require access to the internal activations of the LLMs.
Third, the learned approaches need training data and differ with the LLM. Our approach measures the
diversity of the reasoning paths themselves through their embeddings, allocates
a fixed budget across all prompts, and does not need any training or correct
answers.

The third line of work is on adaptive allocation in multi-armed bandits
\citep{lattimore_bandit_2020}. \citet{antos_active_2010} and
\citet{carpentier_upper-confidence-bound_2011} estimate the means of all arms
and minimize the maximum error, which is attained when each arm is pulled
proportionally to its variance. \citet{carpentier_finite_2011} minimize the
error of a stratified estimate, which is attained by Neyman allocation
\citep{neyman_two_1934}, where each arm is pulled proportionally to its standard
deviation. \citet{lalitha_fixed-budget_2023} adapt to unknown reward variances in
best-arm identification, and \citet{fontaine_online_2021} minimize the trace of a
covariance matrix in online optimal design. \citet{saha_llm-as-judge_2026} apply
variance-adaptive allocation to scalar scores of LLM judges. In all of these
works, the observations are scalar. In our setting, the observation is the
embedding of a reasoning path, which is a vector, and no score of the reasoning
path is needed.

\section{Problem Statement}
\label{sec:problem}

We have $N$ prompts, which we index by $i \in [N] = \{1, \dots, N\}$. For any
prompt, the LLM can generate reasoning paths. Each reasoning path is an
independent sample from the distribution of the LLM conditioned on the prompt.
An embedding model maps a reasoning path to a vector in $\R^d$ with unit norm,
which we call a \emph{reasoning embedding}. We denote the reasoning embedding of
the $t$-th reasoning path for prompt $i$ by $X_{i, t} \in \R^d$. The reasoning
embeddings of prompt $i$ are i.i.d.\ with mean $\mu_i = \E[X_{i, t}]$ and
covariance matrix
$\Sigma_i = \E[(X_{i, t} - \mu_i) (X_{i, t} - \mu_i)^\top]$. Both are unknown.

We define the \emph{diversity of reasoning} for prompt $i$ as the variance of
its reasoning embeddings,
\begin{equation}
    \label{eq:diversity}
    \sigma_i^2
        = \E\left[\|X_{i, t} - \mu_i\|_2^2\right]
        = \mathrm{tr}(\Sigma_i)\,.
\end{equation}
The diversity is the sum of the variances of the individual embedding
dimensions, which are the diagonal entries of $\Sigma_i$. Therefore,
$\sigma_i^2$ is the total variance of the reasoning embeddings.
The diversity is zero when all reasoning paths for the prompt have the same
reasoning embedding, and it increases as the reasoning embeddings spread out. We
relate this definition to the cosine similarity of reasoning paths in
\Cref{sec:theory}.

The definition depends on the embedding model. We assume that reasoning paths
with different reasoning have different reasoning embeddings, so that the
variance of the reasoning embeddings of a prompt increases with the diversity of
its reasoning. Embedding models can be sensitive to the wording of text and
insensitive to small differences in its logic, such as a flipped sign in one
step. Two reasoning paths with such a difference can have nearly the same
reasoning embedding, although their reasoning differs. This is a trade-off that
we make. The reasoning embeddings give us an efficient way of measuring
differences between reasoning paths, since each reasoning path is embedded only
once and no pairs of reasoning paths are compared, but we lose some accuracy
when the embedding model misses such differences. The allocation
depends only on the variances of the prompts relative to each other
(\Cref{sec:theory}), and thus it is sufficient that the variances of the
reasoning embeddings order the prompts in the same way as the diversity of
their reasoning. We validate this in
\Cref{sec:experiments} with diversity metrics that do not use the embeddings.
These metrics measure the wording of the reasoning paths, and we leave logical
differences between reasoning paths for future work.

We have a budget of $B$ reasoning paths, which is shared by all prompts. The
budget represents the computational cost of reasoning, since the cost of
generating and using reasoning paths increases with their number
(\Cref{sec:intro}). An
\emph{allocation} is a vector $(k_1, \dots, k_N)$ of positive integers such that
$\sum_{i = 1}^N k_i = B$, where $k_i$ is the number of reasoning paths generated
for prompt $i$. Uniform allocation is $k_i = \lfloor B / N \rfloor$ for all prompts.

The generated reasoning paths for a prompt are a sample of all reasoning that the
LLM can produce for it. We measure how well the sample
represents that reasoning by the error of the mean reasoning embedding,
\begin{equation}
    \label{eq:mean-embedding}
    \hat{\mu}_i = \frac{1}{k_i} \sum_{t = 1}^{k_i} X_{i, t}\,,
\end{equation} 
which is an estimate of $\mu_i$. The objective is to minimize the total error
over all prompts,
\begin{equation}
    \label{eq:objective}
    \mathcal{L}(k_1, \dots, k_N)
        = \sum_{i = 1}^N \E\left[\|\hat{\mu}_i - \mu_i\|_2^2\right]\,,
\end{equation}
where the allocation $k_1, \dots, k_N$ is fixed. The expectation in the error of
prompt $i$ is over the $k_i$ reasoning paths that the LLM generates for prompt
$i$, and thus over their reasoning embeddings $X_{i, 1}, \dots, X_{i, k_i}$.
The error of prompt $i$ decreases with $k_i$ and increases with $\sigma_i^2$
(\Cref{sec:theory-error}). Therefore, a prompt with more diverse reasoning needs more
reasoning paths to attain the same error.

The diversity of reasoning is unknown in advance, and thus the allocation that
minimizes \eqref{eq:objective} cannot be computed before the reasoning paths
are generated.

\section{Algorithm}
\label{sec:algorithm}

Our algorithm is adaptive diversity-based allocation. Its goal is to allocate
more reasoning paths to prompts with more diverse reasoning. To attain this
goal, we devise a greedy rule. The rule generates reasoning paths one at a
time, and each time chooses the prompt with the highest ratio of the square
root of its diversity of reasoning to the number of its reasoning paths. We
show in
\Cref{sec:theory} that this rule closely approximates Neyman allocation
\citep{neyman_two_1934}, where the number of reasoning paths of a prompt is
proportional to the standard deviation of its reasoning embeddings. The
diversity of reasoning $\sigma_i^2$ in \eqref{eq:diversity} is unknown in
advance, and thus the allocation cannot be computed before the reasoning paths
are generated. Therefore, the algorithm is adaptive. It estimates $\sigma_i^2$
from the $k_i$ reasoning embeddings of prompt $i$ that it has observed by
\begin{equation}
    \label{eq:diversity-estimate}
    \hat{\sigma}_i^2
        = \frac{1}{k_i - 1} \sum_{t = 1}^{k_i} \|X_{i, t} - \hat{\mu}_i\|_2^2\,,
\end{equation}
where $\hat{\mu}_i$ is their mean in \eqref{eq:mean-embedding}. This is the
trace of their sample covariance matrix. Its square root $\hat{\sigma}_i$ is
the estimate of the standard deviation of the reasoning embeddings. The
algorithm observes only the
reasoning paths and their embeddings, and thus it needs only an LLM that can be
sampled and an embedding model. It does not observe if a reasoning path is
correct, it does not parse answers from the reasoning paths, and it does not
access the internals of the LLM. Its pseudocode is in
\Cref{alg:allocation}, and we analyze it in \Cref{sec:theory}.

\begin{algorithm}[t]
\caption{Adaptive diversity-based allocation.}
\label{alg:allocation}
\begin{algorithmic}[1]
\State \textbf{Input:} $N$ prompts, budget $B \geq 2 N$
\For{$i = 1, \dots, N$}
    \State Generate $2$ reasoning paths for prompt $i$
    \State Compute their reasoning embeddings
    \State $k_i \gets 2$
    \State Compute $\hat{\sigma}_i^2$ as in \eqref{eq:diversity-estimate}
\EndFor
\For{$t = 2 N + 1, \dots, B$}
    \State $I_t \gets \arg\max_{i \in [N]} \hat{\sigma}_i / k_i$
    \State Generate one reasoning path for prompt $I_t$
    \State Compute its reasoning embedding
    \State $k_{I_t} \gets k_{I_t} + 1$
    \State Update $\hat{\sigma}_{I_t}^2$ as in \eqref{eq:diversity-estimate}
\EndFor
\State \textbf{Output:} Reasoning paths of all prompts
\end{algorithmic}
\end{algorithm}

The algorithm proceeds in $B$ rounds and generates one reasoning path in each
round. In round $t \in [B]$, it chooses a prompt $I_t \in [N]$, the LLM
generates one reasoning path for prompt $I_t$, and the algorithm observes its
reasoning embedding. The rounds are divided into two stages. In the first
stage, which is the first $2 N$ rounds, the algorithm generates $2$ reasoning
paths for each prompt and computes the initial estimate of the variance of each
prompt. The prompts in this stage are chosen before any reasoning embedding is
observed. We start with $2$ reasoning paths because the estimate in
\eqref{eq:diversity-estimate} is a sample variance, which is not defined for a
single reasoning path. This stage spends $2 N$ reasoning paths of the budget.

In the second stage, the algorithm allocates the remaining $B - 2 N$ reasoning
paths one at a time, based on the reasoning embeddings observed so far. In round
$t = 2 N + 1, \dots, B$, it chooses the prompt
\begin{equation}
    \label{eq:score}
    I_t = \arg\max_{i \in [N]} \frac{\hat{\sigma}_i}{k_i}\,,
\end{equation}
where $k_i$ is the current number of reasoning paths of prompt $i$. Then it
generates one reasoning path for prompt $I_t$ and updates the estimate of its
variance. We call $\hat{\sigma}_i / k_i$ the score
of prompt $i$. The choice in \eqref{eq:score} is the rule in
\eqref{eq:sequential-rule} with $\sigma_i$ replaced by its estimate
$\hat{\sigma}_i$. The square of the score approximates how much one more
reasoning path for prompt $i$ decreases the objective in \eqref{eq:objective}
(\Cref{sec:theory-sequential}). The score is
high when the reasoning paths of the prompt are diverse and when the prompt has
few reasoning paths. For a fixed estimate, it decreases as the prompt gets more
reasoning paths, and thus the algorithm moves on to other prompts. As a result,
prompts with more diverse reasoning are allocated more reasoning paths. After
$B$ rounds, prompt $i$ has $k_i = \sum_{t = 1}^B \mathbbm{1}\{I_t = i\}$
reasoning paths, and $(k_1, \dots, k_N)$ is the allocation of the algorithm.

A limitation of the algorithm is that it does not explore. The variance of a
prompt is initially estimated from $2$ reasoning paths, and the estimate is only
updated when the prompt is chosen. When the $2$ reasoning paths are similar by
chance, the estimate is close to zero, and a prompt with diverse reasoning can
be allocated far fewer reasoning paths than in Neyman allocation. We observe
this in our experiments on DeepMath with Qwen2.5-7B (\Cref{app:exp-results}).
It can be prevented by a lower bound on the estimated standard deviation, where
the score in \eqref{eq:score} is computed with
$\max\{\hat{\sigma}_i, \epsilon\}$ for
some $\epsilon > 0$, or by an upper confidence bound on the variance
\citep{carpentier_upper-confidence-bound_2011,saha_llm-as-judge_2026}. We use
neither in our experiments, and leave them for future work.

The computational cost of the algorithm is dominated by the LLM. The estimate
in \eqref{eq:diversity-estimate} can be computed without storing the reasoning
embeddings. Let $s_i = \sum_{t = 1}^{k_i} X_{i, t}$ be the sum of the reasoning
embeddings of prompt $i$. Since the reasoning embeddings have unit norm and
$\hat{\mu}_i = s_i / k_i$, the sum in \eqref{eq:diversity-estimate} is
\begin{align*}
    \sum_{t = 1}^{k_i} \|X_{i, t} - \hat{\mu}_i\|_2^2
        & = \sum_{t = 1}^{k_i} \|X_{i, t}\|_2^2 - k_i \|\hat{\mu}_i\|_2^2 \\
        & = k_i - \frac{\|s_i\|_2^2}{k_i}\,.
\end{align*}
Therefore, the algorithm only needs to store $s_i$ and $k_i$ for
each prompt, and it updates them in $O(d)$ time when a new reasoning path
arrives. To choose the prompt in round $t$, the algorithm takes the prompt with
the highest score. Only the score of the chosen prompt changes in a round, and
thus the scores can be stored in a max-heap. The prompt with the highest score
is then extracted in $O(\log N)$ time, and its new score is inserted in
$O(\log N)$ time after the reasoning path arrives. The second stage therefore
takes $O((B - 2 N) (d + \log N))$ time, in addition to the time of generating
and embedding the reasoning paths.

\section{Theory}
\label{sec:theory}
This section has three parts. We relate the estimate of the diversity of
reasoning in \eqref{eq:diversity-estimate} to the mean pairwise cosine
similarity of reasoning paths (\Cref{sec:theory-diversity}), derive the
allocation that minimizes the objective in \eqref{eq:objective} when the
diversity is known (\Cref{sec:theory-neyman}), and show that an idealized
variant of \Cref{alg:allocation} that knows the diversity closely approximates
this allocation (\Cref{sec:theory-sequential}). We do not analyze the case
where the diversity is estimated.

\subsection{Diversity of Reasoning and Cosine Similarity}
\label{sec:theory-diversity}

The diversity of reasoning in \eqref{eq:diversity} is the variance of the
reasoning embeddings, and our algorithm estimates it by
\eqref{eq:diversity-estimate}. We show that this estimate is unbiased, and that
it is one minus the mean pairwise cosine similarity of the reasoning paths.
Therefore, our algorithm allocates by a common diversity metric. The second
equality in \eqref{eq:diversity} is a standard identity, which we prove in
\Cref{app:proof-lem-trace}. The next claim is about the estimate of
$\sigma_i^2$ in \eqref{eq:diversity-estimate}.

\begin{lemma}[Estimate of the diversity]
\label{lem:estimate}
Let $X_{i, 1}, \dots, X_{i, k_i}$ be $k_i \geq 2$ i.i.d.\ reasoning embeddings of prompt
$i$, where $k_i$ is fixed, and let $\hat{\sigma}_i^2$ be the estimate of the
diversity of reasoning in \eqref{eq:diversity-estimate}. Then
\begin{equation*}
    \hat{\sigma}_i^2
        = 1 - \frac{2}{k_i (k_i - 1)}
          \sum_{s < t} X_{i, s}^\top X_{i, t}
\end{equation*}
and $\E[\hat{\sigma}_i^2] = \sigma_i^2$.
\end{lemma}
The proof is in \Cref{app:proof-lem-estimate}.

Since the reasoning embeddings have unit norm, $X_{i, s}^\top X_{i, t}$ is the
cosine similarity of two reasoning embeddings. Therefore, the estimate
$\hat{\sigma}_i^2$ is one minus the mean pairwise cosine similarity
of the $k_i$ reasoning paths, and it is unbiased. As a result, allocating by the
variance of the reasoning embeddings is the same as allocating inversely to the
mean pairwise cosine similarity of the reasoning paths, which is a common
diversity metric. A prompt with a lower mean pairwise cosine similarity has a
higher variance, and it is allocated more reasoning paths.

\subsection{Interpretation of the Objective}
\label{sec:theory-error}
\label{sec:theory-neyman}

The objective in \eqref{eq:objective} is the total error of the mean reasoning
embeddings of all prompts. We derive its closed form, the allocation that
minimizes it when the diversity of reasoning is known, and the gain of this
allocation over uniform allocation. We start with the error of a single prompt.

\begin{lemma}[Error of the mean]
\label{lem:error}
For any prompt $i$ and any fixed $k_i \geq 1$, let $\hat{\mu}_i$ in
\eqref{eq:mean-embedding} be the mean of $k_i$ i.i.d.\ reasoning embeddings
$X_{i, 1}, \dots, X_{i, k_i}$ of prompt $i$. Then
\begin{equation*}
    \E\left[\|\hat{\mu}_i - \mu_i\|_2^2\right]
        = \frac{\sigma_i^2}{k_i}\,.
\end{equation*}
\end{lemma}
The proof is in \Cref{app:proof-lem-error}.

By \Cref{lem:error}, the objective in \eqref{eq:objective} is
\begin{equation}
    \label{eq:objective-closed}
    \mathcal{L}(k_1, \dots, k_N)
        = \sum_{i = 1}^N \frac{\sigma_i^2}{k_i}\,.
\end{equation}
The error of a prompt is proportional to its diversity of reasoning and inversely
proportional to its number of reasoning paths.

We now minimize \eqref{eq:objective-closed} when the diversity of reasoning is
known. We ignore that $k_i$ are integers.

\begin{proposition}[Neyman allocation]
\label{prop:neyman}
Let $\sigma_i > 0$ for all $i \in [N]$. Among all $k_1, \dots, k_N > 0$ such
that $\sum_{i = 1}^N k_i = B$, \eqref{eq:objective-closed} is minimized by
\begin{equation}
    \label{eq:neyman}
    k_i^*
        = B \, \frac{\sigma_i}{\sum_{j = 1}^N \sigma_j}\,,
\end{equation}
and its minimum is
$\mathcal{L}(k_1^*, \dots, k_N^*)
= \frac{1}{B} \big(\sum_{i = 1}^N \sigma_i\big)^2$.
\end{proposition}
The proof is in \Cref{app:proof-prop-neyman}.

The allocation in \eqref{eq:neyman} is known as Neyman allocation
\citep{neyman_two_1934}. It allocates reasoning paths to prompts proportionally
to $\sigma_i$, which is the standard deviation of the reasoning embeddings and
the square root of the diversity of reasoning.

Neyman allocation was proposed for stratified sampling, where the mean of a
population is estimated by the weighted mean of the sample means of its strata,
and it minimizes the error of this estimate. We do not estimate the mean of a
population. Our objective is the total error of $N$ estimates, one for each
prompt. Neyman allocation minimizes it because the two problems have the same
form. When each prompt is a stratum with weight $1 / N$, the stratified
estimate is $\frac{1}{N} \sum_{i = 1}^N \hat{\mu}_i$. Since the reasoning paths
of different prompts are independent, its expected squared error is
$\frac{1}{N^2} \sum_{i = 1}^N \sigma_i^2 / k_i$, which is the objective in
\eqref{eq:objective-closed} up to the factor $1 / N^2$. The next claim compares
Neyman allocation to uniform allocation.

\begin{corollary}[Gain over uniform allocation]
\label{cor:gain}
Let $\bar{\sigma} = \frac{1}{N} \sum_{i = 1}^N \sigma_i$ and
$s^2 = \frac{1}{N} \sum_{i = 1}^N (\sigma_i - \bar{\sigma})^2$ be the mean and
the variance of $\sigma_1, \dots, \sigma_N$. Then
\begin{equation*}
    \frac{\mathcal{L}(k_1^*, \dots, k_N^*)}
         {\mathcal{L}(B / N, \dots, B / N)}
        = \frac{1}{1 + s^2 / \bar{\sigma}^2}\,.
\end{equation*}
\end{corollary}
The proof is in \Cref{app:proof-cor-gain}.

The gain depends only on how much $\sigma_i$ differs across prompts. When all
prompts have the same diversity of reasoning, $s^2 = 0$ and uniform allocation is
optimal. The more the diversity of reasoning differs across prompts, the larger
the gain of Neyman allocation.

\subsection{Analysis of an Idealized Algorithm}
\label{sec:theory-sequential}

We analyze an idealized variant of \Cref{alg:allocation}. It knows $\sigma_i$
and uses it in place of the estimate $\hat{\sigma}_i$ in \eqref{eq:score}, and
it starts with one reasoning path for each prompt. The next claim shows that
its allocation is close to Neyman allocation $k_1^*, \dots, k_N^*$ in
\eqref{eq:neyman}, although it allocates one reasoning path at a time and does
not compute Neyman allocation in advance. Neyman allocation is not attained
exactly, since $k_i^*$ is not an integer in general.

\begin{proposition}[Sequential Neyman allocation]
\label{prop:sequential}
Let $\sigma_i > 0$ for all $i \in [N]$ and $B \geq N$. Let $k_{i, t}$ be the
number of reasoning paths of prompt $i$ at the beginning of round $t$. Suppose
that each prompt starts with one reasoning path, $k_{i, N + 1} = 1$ for all
$i \in [N]$, and that in each round $t = N + 1, \dots, B$, one reasoning path is
allocated to the prompt
\begin{equation}
    \label{eq:sequential-rule}
    \arg\max_{i \in [N]} \frac{\sigma_i}{k_{i, t}}\,.
\end{equation}
Let $k_i = k_{i, B + 1}$ be the final number of reasoning paths of prompt $i$,
and let $k_i^* = B \sigma_i / \sum_{j = 1}^N \sigma_j$ be its Neyman allocation
in \eqref{eq:neyman}. Then
\begin{equation*}
    \Big(1 - \frac{N}{B}\Big) k_i^*
        \leq k_i
        \leq k_i^* + 1
\end{equation*}
for all $i \in [N]$.
\end{proposition}
The proof is in \Cref{app:proof-prop-sequential}.

\Cref{prop:sequential} says that the number of reasoning paths $k_i$ that the
idealized algorithm allocates to prompt $i$ is close to its Neyman allocation
$k_i^*$. It exceeds $k_i^*$ by at most one reasoning path, and it is at least
the fraction $1 - N / B$ of $k_i^*$.

\Cref{alg:allocation} differs from the idealized algorithm in two ways. It
replaces $\sigma_i$ with the estimate $\hat{\sigma}_i$ from the reasoning paths
generated so far, and it starts with $2$ reasoning paths for each prompt
instead of one, since the estimate is a sample variance. Therefore,
\Cref{prop:sequential} does not hold exactly for \Cref{alg:allocation}, and we
do not analyze how the error of the estimate affects the allocation.

The rule in \eqref{eq:sequential-rule} has a simple interpretation. By
\eqref{eq:objective-closed}, one more reasoning path for prompt $i$ in round $t$
decreases the objective by
\begin{equation*}
    \frac{\sigma_i^2}{k_{i, t}} - \frac{\sigma_i^2}{k_{i, t} + 1}
        = \frac{\sigma_i^2}{k_{i, t} (k_{i, t} + 1)}\,,
\end{equation*}
which is the square of $\sigma_i / k_{i, t}$ up to the factor
$k_{i, t} / (k_{i, t} + 1)$. Therefore, up to this factor, the rule in
\eqref{eq:sequential-rule} chooses the prompt where one more reasoning path
decreases the objective the most. The greedy rule that chooses the prompt with
the highest $\sigma_i^2 / (k_{i, t} (k_{i, t} + 1))$ is not better in practice.
In our experiments, the two rules allocate the same number of reasoning paths
to $91\%$ of the prompts with the variances of the pools, and their objectives
differ by $0.1\%$ on average with the estimated variances.

\NewCommandCopy{\arxivOriginalIncludegraphics}{\includegraphics}

\ExplSyntaxOn

\RenewDocumentCommand{\includegraphics}{s o o m}
  {
    \str_if_eq:nnTF
      {#4}
      {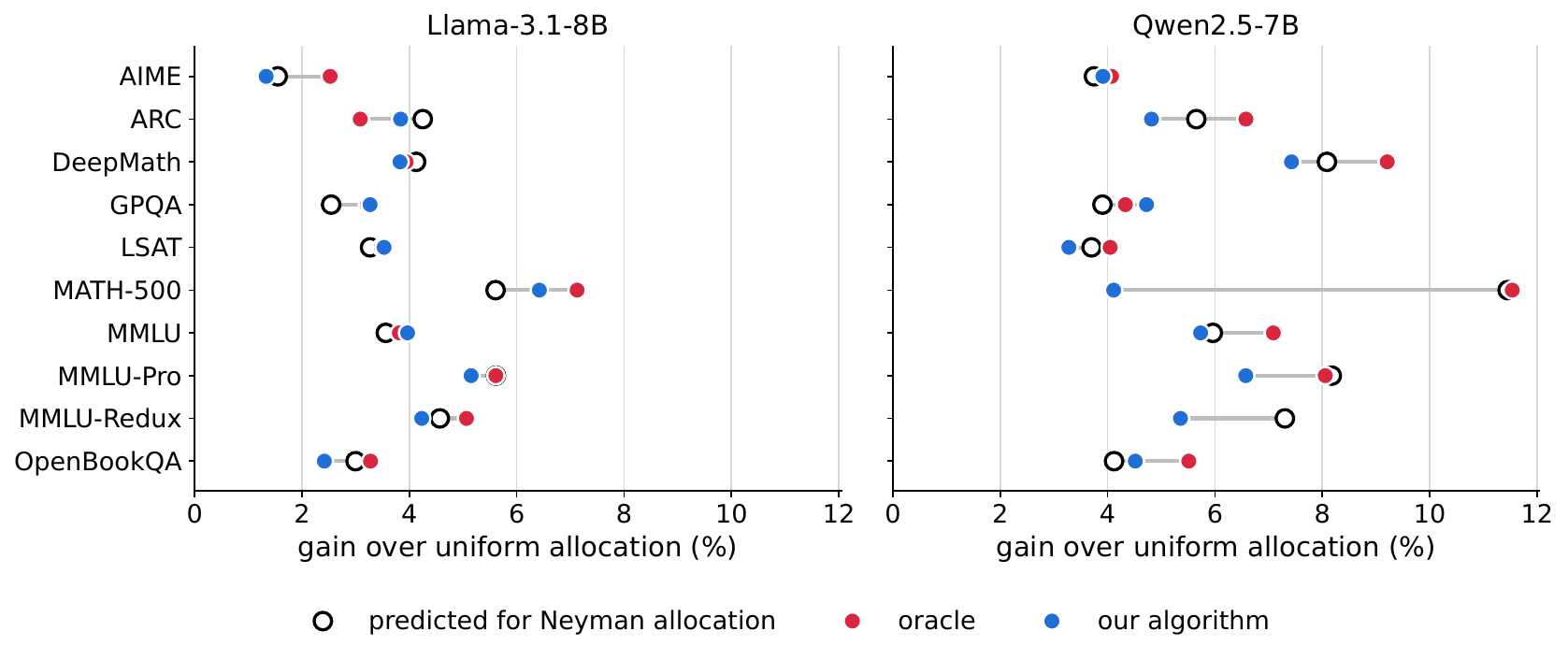}
      {
        \arxivOriginalIncludegraphics[width=0.72\linewidth]{#4}
      }
      {
        \IfBooleanTF{#1}
          {\arxivForwardGraphics{\arxivOriginalIncludegraphics*}{#2}{#3}{#4}}
          {\arxivForwardGraphics{\arxivOriginalIncludegraphics}{#2}{#3}{#4}}
      }
  }

\NewDocumentCommand{\arxivForwardGraphics}{m m m m}
  {
    \IfNoValueTF{#2}
      {#1{#4}}
      {
        \IfNoValueTF{#3}
          {#1[#2]{#4}}
          {#1[#2][#3]{#4}}
      }
  }

\ExplSyntaxOff

\section{Experiments}
\label{sec:experiments}

\begin{figure*}[t]
\centering
\includegraphics[width=0.58\linewidth]{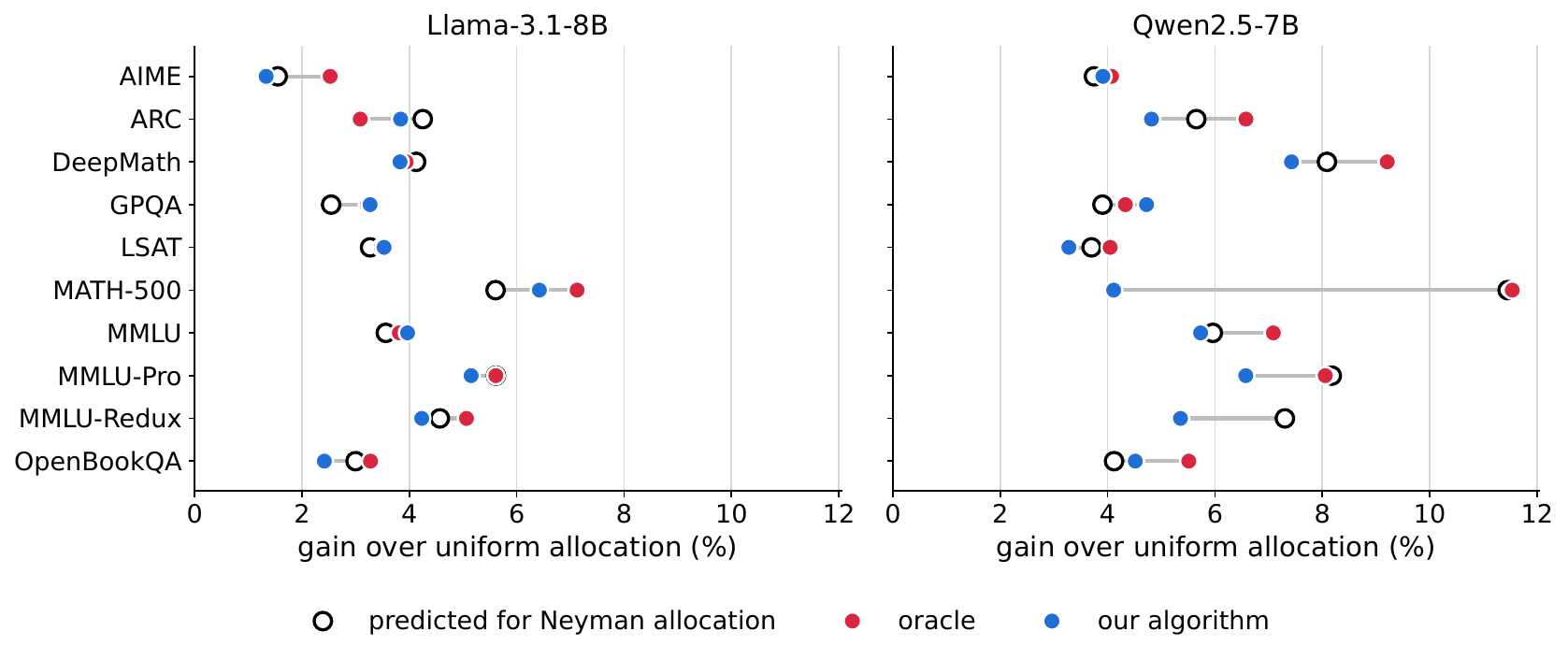}
\caption{Gain over uniform allocation in the embedding difference
(\Cref{sec:results}) on all $20$ tasks, as the mean over $10$ runs. A higher
gain is better. The blue dot is our
algorithm and the red dot is the oracle. The hollow dot is the gain of Neyman
allocation with known variances that is predicted by \Cref{cor:gain}.}
\label{fig:objective}
\end{figure*}

\begin{table*}[t]
\caption{Spearman's rank correlation $\rho$ between the number of reasoning
paths that our algorithm allocates to a prompt and four measures of the
diversity of its pool, on the $20$ tasks, as means over $10$ runs. BLEU is the
mean pairwise BLEU of the pool and Cosine is the mean pairwise cosine
similarity of the pool, where a lower value means more diverse reasoning paths.
Unigrams and Bigrams are the numbers of distinct unigrams and bigrams in the
pool, where a higher number means more diverse reasoning paths. BLEU, Unigrams
and Bigrams do not use the reasoning embeddings. Cosine is one minus the sample
variance of the pool (\Cref{lem:estimate}), and thus its correlation measures
how well the estimated variances recover the order of the prompts.}
\label{tab:correlations}
\begin{center}
\small
\begin{tabular}{l|rrrr|rrrr}
 & \multicolumn{4}{c|}{Llama-3.1-8B} & \multicolumn{4}{c}{Qwen2.5-7B} \\
Reasoning problem & BLEU & Cosine & Unigrams & Bigrams & BLEU & Cosine & Unigrams & Bigrams \\
\hline
AIME & $-0.27$ & $-0.84$ & 0.13 & 0.08 & $-0.26$ & $-0.92$ & 0.28 & 0.28 \\
ARC & $-0.48$ & $-0.92$ & 0.12 & 0.14 & $-0.47$ & $-0.95$ & 0.19 & 0.19 \\
DeepMath & $-0.37$ & $-0.90$ & 0.32 & 0.31 & $-0.44$ & $-0.95$ & 0.50 & 0.50 \\
GPQA & $-0.27$ & $-0.89$ & 0.30 & 0.29 & $-0.49$ & $-0.94$ & 0.50 & 0.48 \\
LSAT & $-0.50$ & $-0.93$ & 0.65 & 0.44 & $-0.59$ & $-0.94$ & 0.69 & 0.61 \\
MATH-500 & $-0.68$ & $-0.93$ & 0.64 & 0.64 & $-0.68$ & $-0.95$ & 0.73 & 0.73 \\
MMLU & $-0.45$ & $-0.92$ & 0.46 & 0.44 & $-0.58$ & $-0.96$ & 0.60 & 0.58 \\
MMLU-Pro & $-0.65$ & $-0.95$ & 0.59 & 0.61 & $-0.67$ & $-0.97$ & 0.69 & 0.69 \\
MMLU-Redux & $-0.48$ & $-0.94$ & 0.31 & 0.35 & $-0.56$ & $-0.96$ & 0.40 & 0.41 \\
OpenBookQA & $-0.60$ & $-0.91$ & 0.40 & 0.44 & $-0.50$ & $-0.93$ & 0.44 & 0.40 \\
\hline
Mean & $-0.48$ & $-0.91$ & 0.39 & 0.38 & $-0.53$ & $-0.95$ & 0.50 & 0.49 \\
\end{tabular}
\end{center}
\end{table*}

Our experiments answer three questions. The first is if our algorithm decreases
the objective in \eqref{eq:objective}, and how close it gets to Neyman allocation
with known variances. The second is if it allocates more reasoning paths to
prompts with more diverse reasoning, as measured by diversity metrics that do
not use the reasoning embeddings. The third is if the reasoning paths that it
generates are less similar than those of uniform allocation. We answer the
three questions in this order in the three paragraphs of \Cref{sec:results}, and
defer all details to \Cref{app:exp}.

\subsection{Setup}
\label{sec:setup}

\paragraph{Tasks.}
We experiment with $10$ reasoning problems: AIME \citep{lin_aime_2025}, ARC
\citep{clark_think_2018},
DeepMath \citep{he_deepmath-103k_2025}, GPQA \citep{rein_gpqa_2023}, LSAT
\citep{zhong_agieval_2023}, MATH-500 \citep{hendrycks_measuring_math_2021}, MMLU
\citep{hendrycks_measuring_2021}, MMLU-Pro \citep{wang_mmlu-pro_2024},
MMLU-Redux \citep{gema_are_2024}, and OpenBookQA \citep{mihaylov_can_2018}. We
use $2$ LLMs, Llama-3.1-8B-Instruct \citep{grattafiori_llama_2024} and
Qwen2.5-7B-Instruct \citep{yang_qwen25_2024}. A reasoning problem with the
reasoning paths of one LLM is a \emph{task}, and thus we have $20$ tasks.
Each task has $N = 100$ prompts, which we sample uniformly at random from
the reasoning problem. The exception is AIME, which has only the $30$ problems
of the 2025 competition, and we use all of them. The reasoning embeddings are
computed by Qwen3-Embedding-0.6B \citep{zhang_qwen3_2025} and normalized to unit
norm.

\paragraph{Reasoning paths.}
\label{sec:theory-pool}
For each prompt, we generate $M = 100$ reasoning paths in advance, which we
call the \emph{pool} of the prompt. The distribution of the reasoning paths of
prompt $i$ is the uniform distribution over its pool. Therefore, the mean
$\mu_i$ is the mean of the reasoning embeddings in the pool and the diversity
of reasoning $\sigma_i^2$ is their variance. Both are known to us and unknown
to our algorithm. All methods sample reasoning paths from the pools without
replacement. The error of prompt $i$ is then
$\frac{M}{M - 1} \sigma_i^2 \left(1 / k_i - 1 / M\right)$ instead of
$\sigma_i^2 / k_i$ in \Cref{lem:error}
\citep[Theorem 2.2]{cochran_sampling_1977}. The factor $\frac{M}{M - 1}$ is the
same for all prompts and the term with $1 / M$ does not depend on the
allocation, and thus Neyman allocation in \eqref{eq:neyman} still minimizes the
total error.

\paragraph{Methods.}
We compare our algorithm (\Cref{alg:allocation}) to two methods. \emph{Uniform
allocation} allocates the same number of reasoning paths to all prompts, which
is the common practice. The \emph{oracle} is our algorithm where the estimate
$\hat{\sigma}_i$ in the score in \eqref{eq:score} is replaced by $\sigma_i$.
The oracle knows the diversity of reasoning in advance, and thus it shows what
our algorithm would attain if the variances were known.

\paragraph{Protocol.}
All methods start with $2$ reasoning paths for each prompt, which our algorithm
needs for the initial estimate of the variance, and then allocate $10 N$ more
reasoning paths. Therefore, the budget is $B = 12 N$ reasoning paths, and
uniform allocation ends with $12$ reasoning paths for each prompt. We run each
method $10$ times on each task.
In each run, the pools are shuffled, and all methods read the reasoning paths of
a prompt in the same order. Therefore, the methods differ only in how many
reasoning paths each prompt gets. We report means over the $10$ runs of a
task, and the means of these over the $20$ tasks.

\subsection{Results}
\label{sec:results}

\paragraph{Our algorithm decreases the objective.}
We measure the objective in \eqref{eq:objective} by the \emph{embedding
difference} $\frac{1}{N} \sum_{i = 1}^N \|\hat{\mu}_i - \mu_i\|_2^2$ at the
end of the budget, where $\mu_i$ is the mean reasoning embedding of the pool of
prompt $i$. Let $D$ and $D_{\mathrm{u}}$ be the embedding differences of a
method and of uniform allocation in the same run. The \emph{gain} of the method
is $100 \, (1 - D / D_{\mathrm{u}})$, which is by how many percent its
embedding difference is lower than that of uniform allocation. The embedding
difference of our algorithm is lower than that of uniform allocation in all
$20$ tasks and in $182$ of $200$ runs (\Cref{fig:objective}). Its gain is
$4.4\%$ on average, and varies from $1.3\%$ to $7.4\%$. The gain of the oracle
is $5.3\%$ on average, from $2.5\%$ to $11.5\%$. Therefore, our algorithm
attains $83\%$ of the gain of the oracle, although it starts with only $2$
reasoning paths per prompt and has to estimate the variances. The gains also
follow the theory. The \emph{predicted gain} is the gain of Neyman allocation
with known variances in \Cref{cor:gain}. It is computed from the variances of
the pools, without running any method, and thus it is a prediction for the
oracle. It is $5.0\%$ on average, from $1.5\%$ to $11.5\%$, and the gains of
the oracle are within $2.0$ percentage points of it in all tasks. The gains are
low because the standard deviation of the reasoning embeddings does not differ
much across prompts in these tasks, and they are the highest in the tasks where
it differs the most. The gains are measured in $10$ runs and are noisy. This is
why our algorithm has a slightly higher gain than the oracle in $6$ tasks. In
expectation, the gain of the oracle is higher in all $20$ tasks
(\Cref{app:exp-results}). The gains in each task are in \Cref{tab:results} in
\Cref{app:exp}.

\paragraph{Our algorithm allocates more reasoning paths to prompts with more
diverse reasoning.}
Our algorithm allocates $17.3$ reasoning paths on average to the $5$ most
diverse prompts of a task and $7.1$ to the $5$ least diverse prompts, while
uniform allocation allocates $12$ to all prompts. The most and least diverse
prompts are those with the highest and lowest $\sigma_i^2$, which is the
quantity that our algorithm estimates. Therefore, we also measure the diversity
of the pool of a prompt by three metrics that do not use the reasoning
embeddings. The first is its mean pairwise BLEU
\citep{papineni_bleu_2002,zhu_texygen_2018}, where a lower value means more
diverse reasoning paths. The second and third are the numbers of distinct
unigrams and bigrams in the pool, where a higher number means more diverse
reasoning paths. We report Spearman's rank correlation $\rho$, over the prompts
in a task, between the number of reasoning paths that our algorithm allocates
to a prompt and each metric of its pool (\Cref{tab:correlations}). The
correlation with the mean pairwise BLEU is $-0.50$ on average, and it is
negative in all $20$ tasks. The correlation with the number of distinct
unigrams and bigrams is $0.45$ and $0.43$ on average, and it is positive in
all $20$ tasks. We also report the correlation with the mean pairwise cosine
similarity of the pool. This metric uses the reasoning embeddings, and it is
one minus the sample variance of the pool (\Cref{lem:estimate}). Its
correlation is $-0.93$ on average, which shows that the estimated variances
recover the order of the prompts by their diversity well.

\paragraph{Our algorithm generates less similar reasoning paths.}
The mean pairwise BLEU of a pool measures the diversity of all reasoning that
the LLM can produce for a prompt. We also measure the diversity of the
reasoning paths that a method actually generates, which are the reasoning paths
that a method using them receives. We report the mean BLEU over all pairs of
reasoning paths that a method generated for the same prompt, over all prompts
in a task, where a lower value means less similar reasoning paths. At the same
budget, it is $0.341$ for our algorithm and $0.366$ for uniform allocation on
average over the tasks, which is $6.9\%$ lower. It is lower in all $20$ tasks
and in all $200$ runs, by $3.4\%$ to $16.6\%$ (\Cref{tab:results} in
\Cref{app:exp}).

\RenewCommandCopy{\includegraphics}{\arxivOriginalIncludegraphics}

\section{Conclusions}
\label{sec:conclusions}

We study the problem of adaptive diversity-based allocation for reasoning, where
a fixed budget of reasoning paths is allocated to prompts, and prompts with more
diverse reasoning are allocated more reasoning paths. We view each prompt as an
arm of a multi-armed bandit, define the diversity of reasoning as the variance
of the reasoning embeddings, and show that the total error of the mean
reasoning embeddings is minimized by Neyman allocation. Our algorithm applies a sequential
rule that closely approximates this allocation, with the variances estimated
from the generated reasoning paths, and uses only the outputs of the LLM and an
embedding model. On $10$ reasoning problems and $2$ LLMs, it estimates the mean
reasoning embeddings more accurately than uniform allocation in all $20$
tasks, and it attains $83\%$ of the gain of an oracle that knows the
variances. It allocates more reasoning paths to prompts with more diverse
reasoning, as measured by BLEU and the number of distinct $n$-grams, which do not use the reasoning
embeddings, and the reasoning paths that it generates are less similar to each
other than those generated by uniform allocation.

\section{Limitations and Future Work}
\label{sec:limitations}

Our algorithm does not explore, and we do not analyze it when the variances are
estimated. A prompt whose variance is underestimated from its first reasoning
paths is allocated too few reasoning paths. A lower bound on the estimated
variance prevents this (\Cref{sec:algorithm}), and an upper confidence bound on
the variance
\citep{carpentier_upper-confidence-bound_2011,saha_llm-as-judge_2026} may lead
to a guarantee. The gains over uniform allocation are modest, because the
standard deviation of the reasoning embeddings does not differ much across
prompts in our tasks (\Cref{cor:gain}). We evaluate the error of the mean reasoning embeddings and
the diversity of the generated reasoning paths, and not the quality of the
responses that are conditioned on them. The reasoning for a prompt can be
diverse because the LLM lacks the knowledge to solve it, and we do not test if
more reasoning paths help there. The main goal of future work is to test if our
allocation improves the accuracy of self-consistency
\citep{wang_self-consistency_2023} and MCR \citep{yoran_answering_2023}.

\section*{AI Use Statement}

Generative AI tools were used to assist with data generation and processing,
qualitative analysis, interpretation of results, hypothesis refinement,
scientific figure preparation, and manuscript editing. The authors reviewed
and verified the AI-assisted work and take full responsibility for the
content of this paper.

\clearpage
\appendix
\onecolumn

\section{Proofs}
\label{app:proofs}

This section has the proofs of all claims in \Cref{sec:theory}.

\subsection{Variance of a Random Vector}
\label{app:proof-lem-trace}

The second equality in \eqref{eq:diversity} follows from the next claim, which
holds for any random vector.

\begin{lemma}[Variance of a random vector]
\label{lem:trace}
Let $X \in \R^d$ be a random vector with mean $\mu$ and covariance matrix
$\Sigma$. Then $\E[\|X - \mu\|_2^2] = \mathrm{tr}(\Sigma)$.
\end{lemma}

\begin{proof}
For any vector $v$, $\|v\|_2^2 = \mathrm{tr}(v v^\top)$. The trace and the
expectation are linear, and thus they can be exchanged,
\begin{align*}
    \E\left[\|X - \mu\|_2^2\right]
        & = \E\left[\mathrm{tr}\left((X - \mu) (X - \mu)^\top\right)\right] \\
        & = \mathrm{tr}\left(\E\left[(X - \mu) (X - \mu)^\top\right]\right)
          = \mathrm{tr}(\Sigma)\,.
\end{align*}
This completes the proof.
\end{proof}

\subsection{Proof of \texorpdfstring{\Cref{lem:estimate}}{Lemma}}
\label{app:proof-lem-estimate}

\begin{proof}
Since the reasoning embeddings have unit norm,
\begin{equation*}
    \sum_{t = 1}^{k_i} \|X_{i, t} - \hat{\mu}_i\|_2^2
        = k_i - k_i \|\hat{\mu}_i\|_2^2\,.
\end{equation*}
Moreover, by the definition of $\hat{\mu}_i$ in \eqref{eq:mean-embedding},
\begin{equation*}
    k_i^2 \|\hat{\mu}_i\|_2^2
        = \sum_{s = 1}^{k_i} \sum_{t = 1}^{k_i} X_{i, s}^\top X_{i, t}\,.
\end{equation*}
The double sum has $k_i^2$ terms. The $k_i$ terms with $s = t$ are
$X_{i, s}^\top X_{i, s} = \|X_{i, s}\|_2^2 = 1$. In the remaining terms,
$s \neq t$, and each pair of different reasoning embeddings appears twice, as
$X_{i, s}^\top X_{i, t}$ and as $X_{i, t}^\top X_{i, s}$, which are equal.
Therefore,
\begin{equation*}
    \sum_{s = 1}^{k_i} \sum_{t = 1}^{k_i} X_{i, s}^\top X_{i, t}
        = k_i + 2 \sum_{s < t} X_{i, s}^\top X_{i, t}\,,
\end{equation*}
where the last sum is over all pairs $1 \leq s < t \leq k_i$. We combine the
three equalities and get
\begin{align*}
    \hat{\sigma}_i^2
        & = \frac{k_i - k_i \|\hat{\mu}_i\|_2^2}{k_i - 1}
          = \frac{k_i - 1 - \frac{2}{k_i} \sum_{s < t} X_{i, s}^\top X_{i, t}}
                 {k_i - 1} \\
        & = 1 - \frac{2}{k_i (k_i - 1)} \sum_{s < t} X_{i, s}^\top X_{i, t}\,,
\end{align*}
which is the first claim. For the second claim, we take the expectation of the
first claim. For $s \neq t$, $X_{i, s}$ and $X_{i, t}$ are independent, and thus
\begin{equation*}
    \E\left[X_{i, s}^\top X_{i, t}\right]
        = \E[X_{i, s}]^\top \E[X_{i, t}]
        = \|\mu_i\|_2^2\,.
\end{equation*}
The sum over $s < t$ has $k_i (k_i - 1) / 2$ terms, and thus
\begin{align*}
    \E\left[\hat{\sigma}_i^2\right]
        & = 1 - \frac{2}{k_i (k_i - 1)} \cdot \frac{k_i (k_i - 1)}{2}
          \|\mu_i\|_2^2 \\
        & = 1 - \|\mu_i\|_2^2
          = \sigma_i^2\,,
\end{align*}
where the last equality holds because $\|X_{i, t}\|_2 = 1$, and thus
\begin{equation*}
    \sigma_i^2
        = \E\left[\|X_{i, t}\|_2^2\right] - \|\mu_i\|_2^2
        = 1 - \|\mu_i\|_2^2\,.
\end{equation*}
\end{proof}

\subsection{Proof of \texorpdfstring{\Cref{lem:error}}{Lemma}}
\label{app:proof-lem-error}

\begin{proof}
By the definition of $\hat{\mu}_i$ in \eqref{eq:mean-embedding},
\begin{equation*}
    \|\hat{\mu}_i - \mu_i\|_2^2
        = \frac{1}{k_i^2} \sum_{s = 1}^{k_i} \sum_{t = 1}^{k_i}
          (X_{i, s} - \mu_i)^\top (X_{i, t} - \mu_i)\,.
\end{equation*}
For $s \neq t$, the expectation of the summand is zero, because $X_{i, s}$ and
$X_{i, t}$ are independent and $\E[X_{i, t} - \mu_i] = 0$. For $s = t$, it is
$\sigma_i^2$ by \eqref{eq:diversity}. Therefore, the expectation of the double
sum is $k_i \sigma_i^2$.
\end{proof}

\subsection{Proof of \texorpdfstring{\Cref{prop:neyman}}{Proposition}}
\label{app:proof-prop-neyman}

\begin{proof}
By the Cauchy-Schwarz inequality,
\begin{align*}
    \Big(\sum_{i = 1}^N \sigma_i\Big)^2
        & = \Big(\sum_{i = 1}^N \frac{\sigma_i}{\sqrt{k_i}} \sqrt{k_i}\Big)^2 \\
        & \leq \Big(\sum_{i = 1}^N \frac{\sigma_i^2}{k_i}\Big)
          \Big(\sum_{i = 1}^N k_i\Big)
          = B \, \mathcal{L}(k_1, \dots, k_N)\,.
\end{align*}
Therefore, the objective is at least $\frac{1}{B} (\sum_{i = 1}^N \sigma_i)^2$
for any allocation. Equality in the Cauchy-Schwarz inequality holds only if the
two vectors are proportional. Here the two vectors have entries
$\sigma_i / \sqrt{k_i}$ and $\sqrt{k_i}$ for $i \in [N]$. Therefore, the
inequality is an equality only if $\sigma_i / \sqrt{k_i}$ is proportional to
$\sqrt{k_i}$, which means that $k_i$ is proportional to $\sigma_i$. Together
with $\sum_{i = 1}^N k_i = B$, this gives \eqref{eq:neyman}.
\end{proof}

\subsection{Proof of \texorpdfstring{\Cref{cor:gain}}{Corollary}}
\label{app:proof-cor-gain}

\begin{proof}
By \eqref{eq:objective-closed}, the objective of uniform allocation is
$\frac{N}{B} \sum_{i = 1}^N \sigma_i^2$. By \Cref{prop:neyman}, the objective of
Neyman allocation is $\frac{N^2}{B} \bar{\sigma}^2$. Their ratio is
$\bar{\sigma}^2 / (\frac{1}{N} \sum_{i = 1}^N \sigma_i^2)$, and
$\frac{1}{N} \sum_{i = 1}^N \sigma_i^2 = \bar{\sigma}^2 + s^2$.
\end{proof}

\subsection{Proof of \texorpdfstring{\Cref{prop:sequential}}{Proposition}}
\label{app:proof-prop-sequential}

\begin{proof}
The rule in \eqref{eq:sequential-rule} chooses the prompt with the highest
$\sigma_i / k_{i, t}$ in round $t$. Let $k_1, \dots, k_N$ be the final
allocation and fix any prompts $i$ and $j$. We show that
\begin{equation}
    \label{eq:sequential-pair}
    \sigma_j k_i \geq \sigma_i (k_j - 1)\,.
\end{equation}
If $k_j = 1$, the right-hand side is zero. Otherwise, consider the last round
$t$ where prompt $j$ was chosen. At the beginning of that round,
$k_{j, t} = k_j - 1$ and $k_{i, t} \leq k_i$, since the number of reasoning paths
of a prompt never decreases, and thus
$\sigma_j / (k_j - 1) = \sigma_j / k_{j, t} \geq \sigma_i / k_{i, t}
\geq \sigma_i / k_i$. This proves
\eqref{eq:sequential-pair}. We sum \eqref{eq:sequential-pair} over
$j \in [N]$ and get
$k_i \sum_{j = 1}^N \sigma_j \geq \sigma_i (B - N)$, which is the lower bound.
We exchange $i$ and $j$ in \eqref{eq:sequential-pair}, sum over $j \in [N]$,
and get $B \sigma_i \geq (k_i - 1) \sum_{j = 1}^N \sigma_j$, which is the upper
bound.
\end{proof}

\clearpage

\section{Details of the Experiments}
\label{app:exp}

This section has all details of the experiments in \Cref{sec:experiments}. We describe the
setup in \Cref{app:exp-setup}, define the metrics in \Cref{app:exp-metrics}, and discuss the
results in more detail in \Cref{app:exp-results}.

\subsection{Setup}
\label{app:exp-setup}

\paragraph{Reasoning problems.}
We experiment with $10$ reasoning problems. Seven of them are multiple-choice
problems: ARC \citep{clark_think_2018}, GPQA \citep{rein_gpqa_2023}, LSAT
\citep{zhong_agieval_2023}, MMLU \citep{hendrycks_measuring_2021}, MMLU-Pro
\citep{wang_mmlu-pro_2024}, MMLU-Redux \citep{gema_are_2024}, and OpenBookQA
\citep{mihaylov_can_2018}. Three of them have free-form mathematical answers:
AIME \citep{lin_aime_2025}, DeepMath \citep{he_deepmath-103k_2025}, and MATH-500
\citep{hendrycks_measuring_math_2021}. ARC is the union of its easy and
challenge parts. LSAT is the union of the analytical reasoning, logical
reasoning, and reading comprehension questions of the LSAT in AGIEval. AIME are
the $30$ problems of the 2025 competition. We use the test sets of LSAT,
MATH-500, MMLU, MMLU-Pro, and MMLU-Redux, the training sets of ARC, DeepMath,
and OpenBookQA, and the main set of GPQA. From each reasoning problem, we remove
duplicate questions and sample $100$ questions uniformly at random with a fixed
random seed. The only exception is AIME, where we use all $30$ questions. This
gives $N = 100$ prompts per reasoning problem, $N = 30$ for AIME, and $930$
prompts in total.

\paragraph{Prompts.}
Each prompt is a question followed by an instruction to reason step by step and
to put the final answer in a box. We use the prompt templates of
\citet{fernandez_radar_2025} without any examples. For the mathematical
problems, the instruction is ``Please reason step by step, and put your final
answer within \texttt{\textbackslash boxed\{\}}.'' For the multiple-choice
problems, the prompt starts with ``Answer the following multiple choice
question.'', lists the options labeled by letters after the question, and ends
with ``Please reason step by step, and put your final answer option within
\texttt{\textbackslash boxed\{\}}. Only put the letter in the box, e.g.
\texttt{\textbackslash boxed\{A\}}. There is only one correct answer.'' The
options of GPQA are permuted randomly with a fixed random seed. The system
prompt is ``You are a helpful assistant.'' for all reasoning problems.

\paragraph{LLMs and reasoning paths.}
We experiment with $2$ LLMs, Llama-3.1-8B-Instruct
\citep{grattafiori_llama_2024} and Qwen2.5-7B-Instruct \citep{yang_qwen25_2024}.
A reasoning problem with the reasoning paths of one LLM is a \emph{task}, and
thus we have $20$ tasks with $1{,}860$ prompts in total. For each prompt in
each task, we generate $M = 100$ reasoning paths in advance, each with at
most $8{,}192$ tokens. We call them the \emph{pool} of the prompt. A reasoning
path is the whole response of the LLM, which includes its final answer. In
total, we generate $186{,}000$ reasoning paths. All methods draw reasoning paths
from the pools, and no reasoning path is generated when the methods are
compared. This makes the comparison reproducible and guarantees that all methods
see the same reasoning paths.

We report statistics of the tasks in \Cref{tab:datasets}. The accuracy of a
prompt is the fraction of its $100$ reasoning paths with the correct final
answer. The tasks differ considerably. The accuracy is from $1.0\%$ to
$97.6\%$, and the mean length of a reasoning path is from $1{,}186$ to
$10{,}768$ characters.

\begin{table}[t]
\caption{Statistics of the $20$ tasks. Type is the type of the answer,
multiple choice or free-form mathematical. Accuracy is the percentage of
reasoning paths with the correct final answer. Length is the mean number of
characters of a reasoning path. Diversity is the sample variance of the
reasoning embeddings of a pool, which is $\frac{100}{99} \sigma_i^2$
(\Cref{app:exp-setup}). We report its mean and its range over the prompts.}
\label{tab:datasets}
\begin{center}
\small
\begin{tabular}{llr|rrrr|rrrr}
 & & & \multicolumn{4}{c|}{Llama-3.1-8B} & \multicolumn{4}{c}{Qwen2.5-7B} \\
Reasoning problem & Type & $N$ & Accuracy & Length & \multicolumn{2}{c|}{Diversity (mean, range)} & Accuracy & Length & \multicolumn{2}{c}{Diversity (mean, range)} \\
\hline
AIME & math & 30 & 1.0 & 10{,}768 & 0.112 & 0.063--0.177 & 8.7 & 2{,}607 & 0.047 & 0.016--0.088 \\
ARC & choice & 100 & 94.1 & 1{,}194 & 0.066 & 0.017--0.139 & 97.6 & 1{,}309 & 0.040 & 0.011--0.096 \\
DeepMath & math & 100 & 28.9 & 6{,}020 & 0.064 & 0.011--0.167 & 55.8 & 2{,}204 & 0.029 & 0.003--0.084 \\
GPQA & choice & 100 & 26.3 & 6{,}180 & 0.088 & 0.009--0.155 & 35.8 & 2{,}139 & 0.074 & 0.008--0.134 \\
LSAT & choice & 100 & 51.2 & 2{,}375 & 0.079 & 0.034--0.162 & 59.3 & 2{,}230 & 0.065 & 0.025--0.145 \\
MATH-500 & math & 100 & 37.4 & 4{,}876 & 0.063 & 0.017--0.143 & 64.8 & 1{,}632 & 0.023 & 0.002--0.083 \\
MMLU & choice & 100 & 75.2 & 1{,}651 & 0.077 & 0.021--0.180 & 78.1 & 1{,}497 & 0.058 & 0.013--0.127 \\
MMLU-Pro & choice & 100 & 50.8 & 3{,}512 & 0.077 & 0.011--0.161 & 59.7 & 2{,}002 & 0.058 & 0.008--0.171 \\
MMLU-Redux & choice & 100 & 74.8 & 1{,}669 & 0.069 & 0.015--0.147 & 77.2 & 1{,}493 & 0.051 & 0.010--0.232 \\
OpenBookQA & choice & 100 & 82.0 & 1{,}247 & 0.080 & 0.018--0.144 & 86.5 & 1{,}186 & 0.058 & 0.016--0.132 \\
\end{tabular}
\end{center}
\end{table}

\paragraph{Reasoning embeddings.}
We embed each reasoning path by Qwen3-Embedding-0.6B \citep{zhang_qwen3_2025}.
The reasoning embedding is the output of the embedding model at the last token
of the reasoning path, normalized to unit norm. Its dimension is $d = 1{,}024$.
Reasoning paths longer than $8{,}000$ tokens are truncated.

\paragraph{Methods.}
We compare three methods. The first is our algorithm (\Cref{alg:allocation}).
The second is \emph{uniform allocation}, which allocates reasoning paths to
prompts in a round-robin fashion, and thus all prompts get the same number of
reasoning paths. This is the common practice (\Cref{sec:intro}). The third is
the \emph{oracle}, which is our algorithm where the estimate
$\hat{\sigma}_i$ in the score in \eqref{eq:score} is replaced by $\sigma_i$,
the standard deviation of the reasoning embeddings of the pool of prompt $i$
(\Cref{sec:theory-pool}). The oracle knows the diversity of reasoning of all
prompts in advance, and thus it cannot be used in practice. It shows what our
algorithm would attain if the variances were known. We compute the variance of
a pool with the normalization $1 / (M - 1)$, as in
\eqref{eq:diversity-estimate}, which is $\frac{M}{M - 1} \sigma_i^2$. This
factor is the same for all prompts, and thus it does not change any
allocation, gain, or rank correlation. \Cref{tab:datasets} reports this
variance.

\paragraph{Budget.}
The budget is $B = 12 N$ reasoning paths, which is $1{,}200$ per task and
$360$ for AIME. All methods start with $2$ reasoning paths for each prompt and
then allocate $10 N$ reasoning paths, one at a time. Uniform allocation ends
with exactly $12$ reasoning paths for each prompt.

\paragraph{Runs.}
We run each method $10$ times on each task. At the beginning of a run, the
pool of each prompt is shuffled, and all methods then read the reasoning paths
of the prompt in that order. Therefore, the methods draw reasoning paths from a
pool without replacement (\Cref{sec:theory-pool}), and the reasoning paths of a
prompt under two methods are nested. The method that allocates fewer reasoning
paths to the prompt holds the first reasoning paths of the other method. As a
result, the methods differ only in how many reasoning paths each prompt gets,
and not in which reasoning paths are drawn. The runs differ in how the pools are
shuffled. The largest number of reasoning paths that any method allocates to a
prompt is $27$, and thus no pool is exhausted.

\paragraph{Reporting.}
We compute each metric in each run and average it over the $10$ runs of a
task. When we report a single number, it is the mean over the $20$ tasks.
We also report in how many tasks and in how many of the $200$ runs a claim
holds.

\subsection{Metrics}
\label{app:exp-metrics}

\paragraph{Objective.}
Our first metric is the objective in \eqref{eq:objective}. We report the
\emph{embedding difference}
$\frac{1}{N} \sum_{i = 1}^N \|\hat{\mu}_i - \mu_i\|_2^2$ at the end of the
budget, where $\hat{\mu}_i$ is the mean reasoning embedding of the reasoning
paths allocated to prompt $i$, as in \eqref{eq:mean-embedding}, and the unknown
$\mu_i$ is replaced by the mean of the $M = 100$ reasoning embeddings of the
pool of prompt $i$. Its expectation
is $\frac{1}{N} \sum_{i = 1}^N \frac{M}{M - 1} \sigma_i^2 (1 / k_i - 1 / M)$
(\Cref{sec:theory-pool}), which we call the \emph{expected embedding difference}. The embedding
difference is the error in \eqref{eq:objective} measured against the pools. We
report the gain of a method, which is by how many percent its embedding
difference is lower than that of uniform allocation.

\paragraph{Diversity of a pool.}
We measure the diversity of the $100$ reasoning paths of a prompt by three
metrics that do not use the reasoning embeddings, and by one that does. The
first is the \emph{mean pairwise BLEU}. For two reasoning paths, we compute the
BLEU score \citep{papineni_bleu_2002} of the first with the second as the
reference, and the BLEU score of the second with the first as the reference, and
average them. We use sacreBLEU \citep{post_call_2018} with $n$-grams up to
length $4$, and scale the score to $[0, 1]$. The mean pairwise BLEU is the
average over all pairs of reasoning paths in the pool. This is a variant of
Self-BLEU \citep{zhu_texygen_2018}. A lower value means more diverse reasoning paths. The
second and third metrics are the \emph{number of distinct unigrams} and the
\emph{number of distinct bigrams} in the pool. We
split each reasoning path into tokens with the tokenizer of sacreBLEU, which is
the one used for BLEU, and take the $n$-grams within each reasoning path, so
that no $n$-gram spans two reasoning paths. An $n$-gram that occurs multiple
times in the pool is counted once. A higher number means more diverse reasoning
paths. The number of distinct $n$-grams also grows with the length of the
reasoning paths, and we do not control for the length. The last metric is the
\emph{mean pairwise cosine similarity} of the reasoning embeddings. It is equal
to one minus the sample variance of the pool (\Cref{lem:estimate}), and thus it is not
independent of the signal that the oracle uses.

\paragraph{Allocation and diversity.}
To measure if a method allocates more reasoning paths to prompts with more
diverse reasoning, we compute Spearman's rank correlation $\rho$ between the
number of reasoning paths $k_i$ allocated to a prompt and the diversity of the
pool of that prompt, over the prompts in a task. Uniform allocation is not
included, because it allocates the same $k_i$ to all prompts.

\paragraph{Similarity of the generated reasoning paths.}
To measure how diverse the reasoning paths generated by a method are, we take
all pairs of reasoning paths that the method generated for the same prompt, over
all prompts in a task, and report their mean BLEU and their mean cosine
similarity. A lower value means that the method generated less similar reasoning
paths.

\subsection{Additional Results}
\label{app:exp-results}

\begin{table*}[t]
\caption{Results on the $20$ tasks, as means over $10$ runs. Predicted is the
gain over uniform allocation that \Cref{cor:gain} predicts for Neyman allocation
with known variances, in percent. It is computed from the variances of the pools
and is a prediction for the oracle. Oracle and Ours are the measured gains of the
oracle and of our algorithm, which is by how many percent their embedding difference (\Cref{sec:results}) is lower
than that of uniform allocation.
$\rho$ is Spearman's rank correlation between the number of reasoning paths that
our algorithm allocates to a prompt and the mean pairwise BLEU of its pool. BLEU
is by how many percent the mean BLEU over all pairs of reasoning paths generated
by our algorithm is lower than that of uniform allocation.}
\label{tab:results}
\begin{center}
\small
\begin{tabular}{l|rrrrr|rrrrr}
 & \multicolumn{5}{c|}{Llama-3.1-8B} & \multicolumn{5}{c}{Qwen2.5-7B} \\
Reasoning problem & Predicted & Oracle & Ours & $\rho$ & BLEU & Predicted & Oracle & Ours & $\rho$ & BLEU \\
\hline
AIME & 1.5 & 2.5 & 1.3 & $-0.27$ & 3.7 & 3.7 & 4.1 & 3.9 & $-0.26$ & 3.4 \\
ARC & 4.3 & 3.1 & 3.8 & $-0.48$ & 4.4 & 5.7 & 6.6 & 4.8 & $-0.47$ & 3.9 \\
DeepMath & 4.1 & 3.9 & 3.8 & $-0.37$ & 6.8 & 8.1 & 9.2 & 7.4 & $-0.44$ & 5.2 \\
GPQA & 2.5 & 3.2 & 3.3 & $-0.27$ & 6.5 & 3.9 & 4.3 & 4.7 & $-0.49$ & 6.7 \\
LSAT & 3.3 & 3.5 & 3.5 & $-0.50$ & 4.7 & 3.7 & 4.0 & 3.3 & $-0.59$ & 4.2 \\
MATH-500 & 5.6 & 7.1 & 6.4 & $-0.68$ & 16.6 & 11.5 & 11.5 & 4.1 & $-0.68$ & 12.3 \\
MMLU & 3.6 & 3.8 & 4.0 & $-0.45$ & 4.3 & 6.0 & 7.1 & 5.7 & $-0.58$ & 5.8 \\
MMLU-Pro & 5.6 & 5.6 & 5.2 & $-0.65$ & 14.2 & 8.2 & 8.1 & 6.6 & $-0.67$ & 11.6 \\
MMLU-Redux & 4.6 & 5.1 & 4.2 & $-0.48$ & 5.0 & 7.3 & 5.4 & 5.4 & $-0.56$ & 6.9 \\
OpenBookQA & 3.0 & 3.3 & 2.4 & $-0.60$ & 5.0 & 4.1 & 5.5 & 4.5 & $-0.50$ & 4.2 \\
\hline
Mean & 3.8 & 4.1 & 3.8 & $-0.48$ & 7.1 & 6.2 & 6.6 & 5.0 & $-0.53$ & 6.4 \\
\end{tabular}
\end{center}
\end{table*}

\paragraph{The diversity of reasoning differs across prompts.}
The range of the diversity of reasoning in \Cref{tab:datasets} is wide in all
tasks. On average over the tasks, the variance of the reasoning embeddings
of the $5$ most diverse prompts is $7.3$ times higher than that of the $5$ least
diverse prompts. This ratio is from $2.1$ to $22.8$. The reasoning of
Llama-3.1-8B is more diverse than that of Qwen2.5-7B in all $10$ reasoning
problems. The diversity is not specific to the reasoning embeddings. Spearman's
$\rho$ between the variance of the reasoning embeddings of a prompt and the mean
pairwise BLEU of its pool is $-0.53$ on average, and it is from $-0.71$ to
$-0.28$. Therefore, in all tasks, the prompts with a higher variance of the
reasoning embeddings have reasoning paths that share less of their wording.

\paragraph{Our algorithm decreases the objective.}
We report the gains in \Cref{tab:results} and plot them in
\Cref{fig:objective} in the main text. The embedding difference of our algorithm is lower
than that of uniform allocation in all $20$ tasks and in $182$ of $200$
runs. Its gain is $4.4\%$ on average, and it is from $1.3\%$ to
$7.4\%$. The gain of the oracle is $5.3\%$ on average, from
$2.5\%$ to $11.5\%$, and its embedding difference is lower than that of uniform
allocation in all $20$ tasks and in $194$ of $200$ runs. Therefore, our
algorithm attains $83\%$ of the gain of the oracle, although it starts
with only $2$ reasoning paths per prompt and has to estimate the variances. The
gains match the expected embedding differences in \Cref{app:exp-metrics}, which predict a gain of
$4.7\%$ for our algorithm and of $5.6\%$ for the oracle. The expected gain of
the oracle is higher than that of our algorithm in all $20$ tasks. The gains
in \Cref{tab:results} are measured in $10$ runs and are noisy, and the measured
gain of our algorithm is slightly higher than that of the oracle in $6$
tasks. The predicted gain in \Cref{tab:results} and \Cref{fig:objective} is not an
expected gain of either method in our runs. It is the gain of Neyman allocation
with known variances in \Cref{cor:gain}, computed from the variances of the
pools only. The gains
are higher with Qwen2.5-7B ($5.0\%$ for our algorithm) than with
Llama-3.1-8B ($3.8\%$).

\paragraph{The gains follow the theory.}
\Cref{cor:gain} says that the gain of Neyman allocation depends only on how much
the diversity of reasoning differs across prompts. Its prediction is
$5.0\%$ on average, and it is from $1.5\%$ to $11.5\%$. The gains of the oracle
are within $2.0$ percentage points of the predictions in all tasks
(\Cref{tab:results}), and the tasks with a higher predicted gain have a
higher gain. Spearman's $\rho$
between the predicted gain and the gain over the $20$ tasks is
$0.88$ for the oracle and $0.83$ for our algorithm. The
gains are low because the standard deviation of the reasoning embeddings does
not differ much across prompts in these tasks. The gains of the oracle
are highest in the tasks where it differs the most, such as MATH-500 and
MMLU-Pro with Qwen2.5-7B. The gap between our algorithm and the oracle is the
largest on MATH-500 with Qwen2.5-7B.

\paragraph{Our algorithm allocates more reasoning paths to prompts with more
diverse reasoning.}
Our algorithm allocates $17.3$ reasoning paths on average to the $5$ most diverse
prompts of a task and $7.1$ to the $5$ least diverse prompts, while uniform
allocation allocates $12$ to all prompts. The number of reasoning paths that it
allocates to a prompt is from $2$ to $27$. Spearman's $\rho$ between the number
of allocated reasoning paths and the variance of the reasoning embeddings of the
pool is $0.93$ on average. For the oracle, it is $0.99$. This means that
the estimated variances recover the order of the prompts by their diversity
well.

More importantly, the allocation follows the diversity metrics that do not use
the reasoning embeddings. We show the rank correlations in all $20$ tasks in
\Cref{fig:app-corr}, and the prompts of one task in \Cref{fig:app-scatter}.
Spearman's $\rho$ between the number of allocated reasoning paths and the mean
pairwise BLEU of the pool is $-0.50$ on average. It is from $-0.68$ to $-0.26$,
and thus negative in all $20$ tasks (\Cref{tab:results}). Spearman's $\rho$
with the number of distinct unigrams of the pool is $0.45$ on average, from
$0.12$ to $0.73$, and with the number of distinct bigrams it is $0.43$ on
average, from $0.08$ to $0.73$. Both are positive in all $20$ tasks. All
these correlations have the sign of more reasoning paths for more diverse
reasoning.

\paragraph{Our algorithm generates less similar reasoning paths.}
At the same budget, the reasoning paths generated by our algorithm are less
similar to each other than those generated by uniform allocation. The mean BLEU
over all pairs of reasoning paths for the same prompt is $0.341$ for our
algorithm and $0.366$ for uniform allocation, which is $6.9\%$ lower. It is
lower in all $20$ tasks and in all $200$ runs, by $3.4\%$ to $16.6\%$
(\Cref{tab:results}). The mean cosine similarity over the same pairs is $0.924$
for our algorithm and $0.936$ for uniform allocation, which is $1.3\%$ lower,
again in all $200$ runs. The reason is that our algorithm generates more
reasoning paths, and thus more pairs, for the prompts where the reasoning paths
are less similar. The mean pairwise similarity of a single prompt does not
change in expectation with the number of its reasoning paths.

\paragraph{Limitations.}
We observe two limitations. First, our algorithm minimizes the error of the mean
reasoning embedding, and this does not carry over to all quantities that can be
estimated from the reasoning paths. An example is the estimate of the mean
pairwise BLEU of a pool from the reasoning paths allocated to the prompt. This is
a different quantity from the BLEU of the generated reasoning paths in the
previous paragraph. The expected deviation of this estimate from the value of
the pool (\Cref{eq:app-expected-error}) is $0.0299$ for our algorithm and
$0.0288$ for uniform allocation, which is $3.8\%$ higher, in all $20$ tasks.
The expected deviation of the same estimate for the cosine similarity is $1.7\%$
lower for our algorithm, in all $20$ tasks. Second, our algorithm does not
explore (\Cref{sec:algorithm}). The largest expected embedding difference of a prompt in a
task is on average $26.0\%$ lower than that of uniform allocation. On
DeepMath with Qwen2.5-7B, however, it is $26.6\%$ higher. In this task, the
variances of some prompts are underestimated from the first $2$ reasoning paths,
and these prompts are allocated too few reasoning paths. The oracle does not
have this problem. Its largest expected embedding difference is lower than that of uniform
allocation in all $20$ tasks, by $38.8\%$ on average.

\clearpage

\section{Additional Figures}
\label{app:figures}

This section shows $5$ figures with all tasks and with individual prompts. The setup
and the metrics are those of \Cref{app:exp}. We first state what is common to the
figures.

\paragraph{Methods and panels.}
Figures that compare one adaptive method with uniform allocation have two panels. Panel
(a) compares the oracle to uniform allocation and panel (b) compares our algorithm to
uniform allocation. The two panels of a figure have the same axis limits, so that they can
be compared directly. In all figures, red is the oracle, blue is our algorithm, and orange
is uniform allocation. Uniform allocation is the same in both panels. The number of
reasoning paths that a method allocates to a prompt is $k$. For the oracle, $k$ of a
prompt is the same in all $10$ runs, because the variances of the pools do not depend on
the run. For our algorithm, $k$ of a prompt differs across the runs, because the
estimated variances depend on the reasoning paths that were drawn.

\paragraph{Most and least diverse prompts.}
In each task, we rank the prompts by the variance of the reasoning embeddings of their
pool, $\sigma_i^2$ in \Cref{sec:theory-pool}. The $5$ prompts with the highest
variance are the $5$ most diverse prompts, and the $5$ prompts with the lowest variance
are the $5$ least diverse prompts. They are the same prompts for both methods and in all
runs.

\paragraph{Focus task.}
\Cref{fig:app-scatter} shows a single task, ARC with Llama-3.1-8B. All other figures
show all $20$ tasks.

\paragraph{Averaging.}
Each plotted value is computed in each run and then averaged over the $10$ runs of the
task and the method. No figure averages over tasks.

\paragraph{Expected deviation of the mean pairwise similarity.}
The first limitation in \Cref{app:exp-results} uses one more metric. The mean pairwise
similarity (BLEU or cosine similarity) of $k$ reasoning paths drawn at random from a pool
is an unbiased estimate of the mean pairwise similarity of the pool for any $k$. More
reasoning paths do not move this estimate up or down. They make it less noisy. We measure
the noise by
\begin{equation}
  \label{eq:app-expected-error}
  \text{expected deviation}(k) = \sqrt{\mathbb{E}\left[(U_k - \mu)^2\right]}\,,
\end{equation}
where $U_k$ is the mean pairwise similarity of $k$ reasoning paths drawn uniformly at
random without replacement from the pool, and $\mu$ is the mean pairwise similarity of
the pool. We compute it exactly from the pool, not by simulation. It depends only on the
pool of the prompt and on $k$. A lower value means that the value of the allocated
reasoning paths is closer to the value of the pool.

\paragraph{Share of the pool's distinct $n$-grams recovered.}
Every reasoning path that a method allocates to a prompt is one of the $100$ reasoning
paths of the prompt's pool, and $n$-grams do not cross from one reasoning path into the
next. Therefore, the distinct $n$-grams of the allocated reasoning paths are a subset of
the distinct $n$-grams of the pool. We report their ratio, the number of distinct
$n$-grams of the allocated reasoning paths divided by the number of distinct $n$-grams of
the pool. The denominator is the measure of the diversity of a pool in
\Cref{app:exp-metrics}. The ratio is the share of the pool's wording that the method
recovered, and it is between $0$ and $1$. It grows with $k$ with diminishing returns. When all prompts of a task are
pooled, the two sums are taken over the prompts before the ratio, so a prompt weighs by
the number of distinct $n$-grams of its pool. The diverse prompts have larger pools of
distinct $n$-grams and count more.

\clearpage
\subsection{Share of the Pool's Distinct $n$-grams Recovered on All Tasks}
\label{app:fig-recovered}

\begin{figure}[p]
\centering
  {\small\textbf{(a) Oracle}}\par\vspace{2pt}
  \includegraphics[width=.785\linewidth]{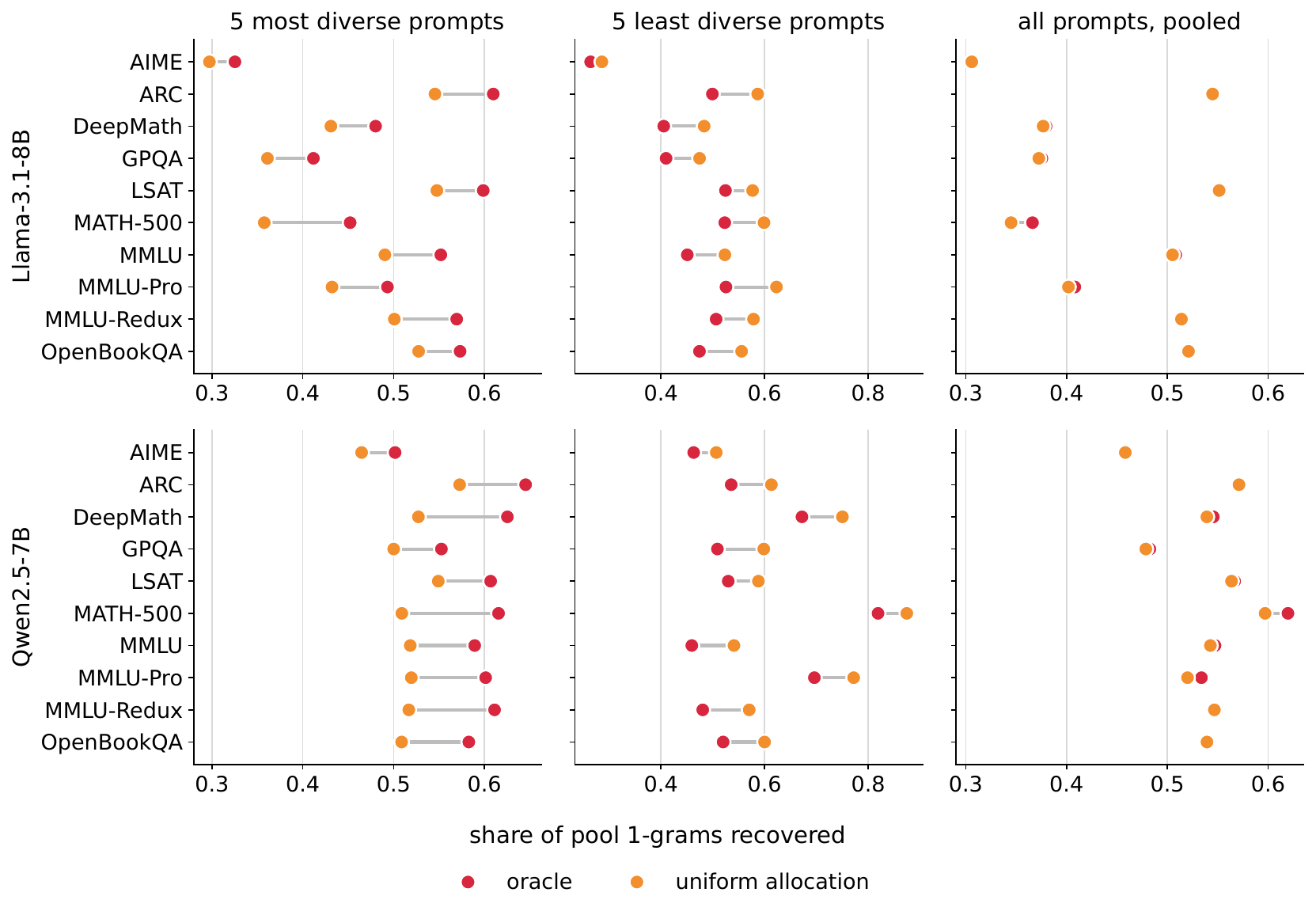}\par\vspace{8pt}
  {\small\textbf{(b) Our algorithm}}\par\vspace{2pt}
  \includegraphics[width=.785\linewidth]{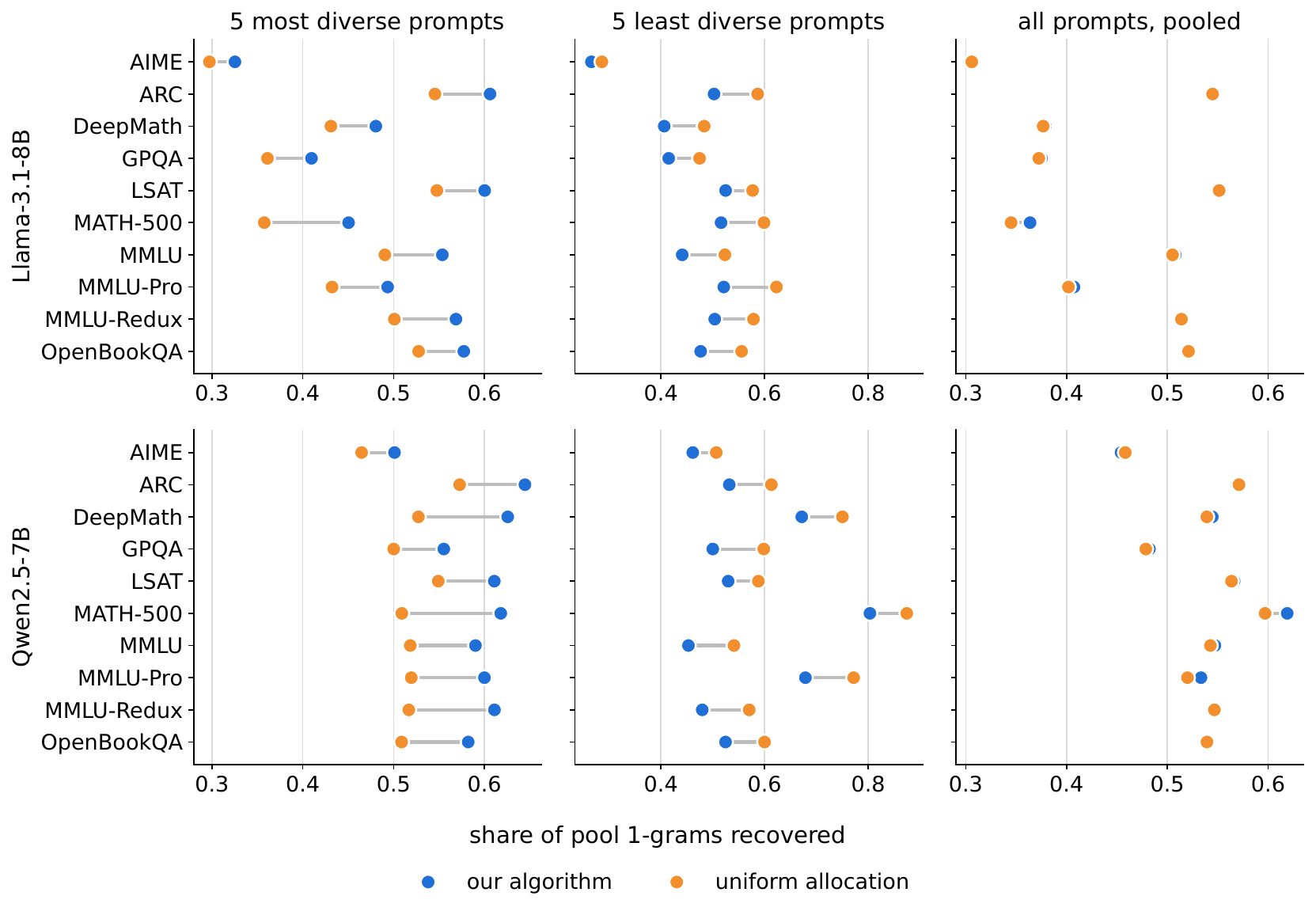}
\caption{Share of the pool's distinct unigrams that the reasoning paths allocated by the
adaptive method (red for the oracle in panel (a), blue for our algorithm in panel (b)) and
by uniform allocation (orange) contain at the end of the budget on all $20$ tasks, as
the mean over $10$ runs. Upper row: Llama-3.1-8B. Lower row: Qwen2.5-7B. Columns: mean
over the $5$ most diverse prompts, mean over the $5$ least diverse prompts, and all prompts
pooled. Higher is better.}
\label{fig:app-recovered1}
\end{figure}

\begin{figure}[p]
\centering
  {\small\textbf{(a) Oracle}}\par\vspace{2pt}
  \includegraphics[width=0.8\linewidth]{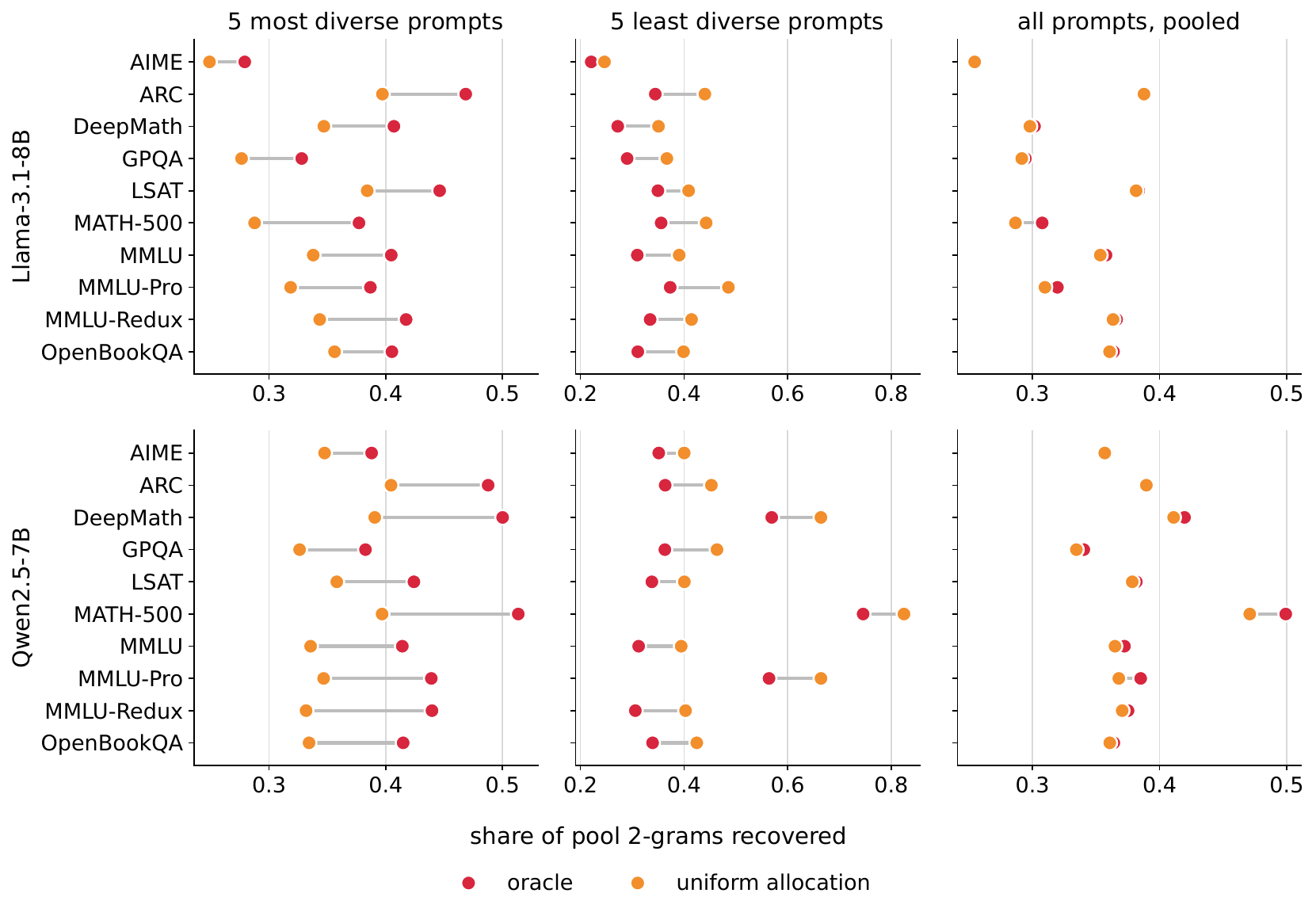}\par\vspace{8pt}
  {\small\textbf{(b) Our algorithm}}\par\vspace{2pt}
  \includegraphics[width=0.8\linewidth]{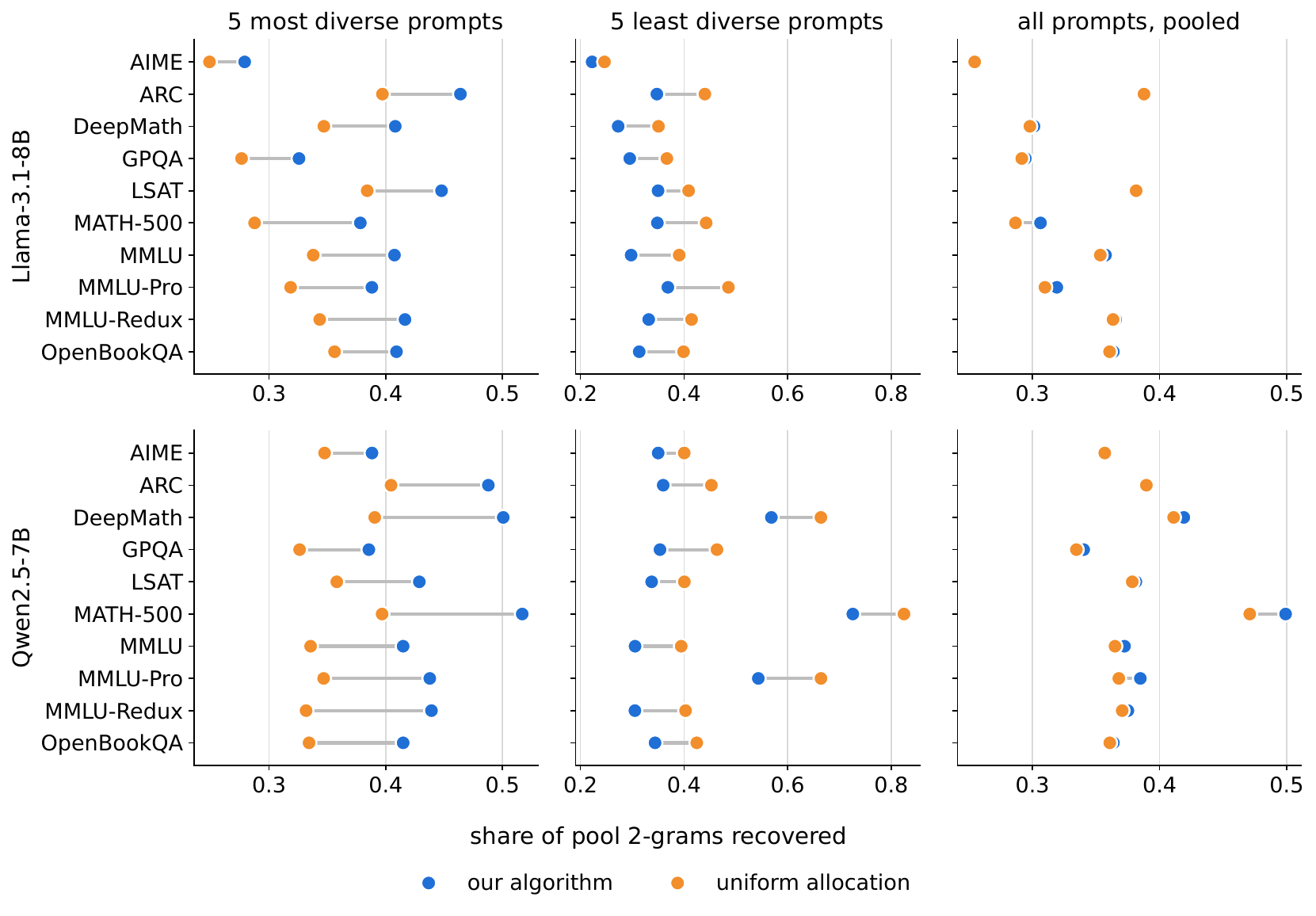}
\caption{Share of the pool's distinct bigrams that the reasoning paths allocated by the
adaptive method (red for the oracle in panel (a), blue for our algorithm in panel (b)) and
by uniform allocation (orange) contain at the end of the budget on all $20$ tasks, as
the mean over $10$ runs. The layout is the same as in \Cref{fig:app-recovered1}. Higher is
better.}
\label{fig:app-recovered2}
\end{figure}

\paragraph{What is plotted.}
\Cref{fig:app-recovered1} shows the share of the pool's distinct unigrams that the
allocated reasoning paths contain at the end of the budget on all $20$ tasks, and
\Cref{fig:app-recovered2} shows the same for bigrams. The upper row of plots is
Llama-3.1-8B and the lower row is Qwen2.5-7B. Each line of a plot is one reasoning
problem. The red dot in panel (a) is the oracle, the blue dot in panel (b) is our
algorithm, the orange dot is uniform allocation, and the grey line connects them. The
$x$-axis is the share of the pool's
distinct $n$-grams recovered. A higher value means that the allocated reasoning paths
contain more of the wording of the pool. Each dot is the mean over $10$ runs of a value
that is computed in one run as follows.
\begin{itemize}
  \item \textbf{$5$ most diverse prompts.} The share is computed for each prompt and
    averaged over the $5$ most diverse prompts.
  \item \textbf{$5$ least diverse prompts.} The same over the $5$ least diverse prompts.
  \item \textbf{All prompts, pooled.} The number of distinct $n$-grams of the allocated
    reasoning paths, summed over all prompts, divided by the number of distinct $n$-grams
    of the pools, summed over all prompts. A prompt with a larger pool of distinct
    $n$-grams has more weight in this ratio.
\end{itemize}

\paragraph{How to read it.}
The share grows with the number of allocated reasoning paths, with diminishing returns.
The first two columns are at different $k$. The adaptive methods allocate more than $12$
reasoning paths to the most diverse prompts and fewer than $12$ to the least diverse
prompts, so they recover more of the pool on the former and less on the latter. The last
column is at the same budget. There, the question is whether moving reasoning paths from
the least diverse prompts to the most diverse prompts recovers more distinct $n$-grams in
total.

\paragraph{What it shows.}
On the $5$ most diverse prompts, both adaptive methods recover a higher share than
uniform allocation in all $20$ tasks, for unigrams and for bigrams. On the $5$ least
diverse prompts, they recover a lower share in all $20$ tasks. On all prompts pooled,
the oracle recovers a higher share of the unigrams in $18$ of $20$ tasks and of the
bigrams in $19$ of $20$ tasks, and our algorithm in $17$ and $16$ of $20$ tasks.
The pooled shares are close. Over the $20$ tasks, the mean pooled share of the
unigrams is $0.495$ for the oracle, $0.494$ for our algorithm and $0.490$ for uniform
allocation, and the mean pooled share of the bigrams is $0.361$, $0.361$ and $0.355$.

\clearpage
\subsection{Gain in Recovered $n$-grams over Uniform Allocation}
\label{app:fig-recovered-gain}

\begin{figure}[p]
\centering
\includegraphics[width=\linewidth]{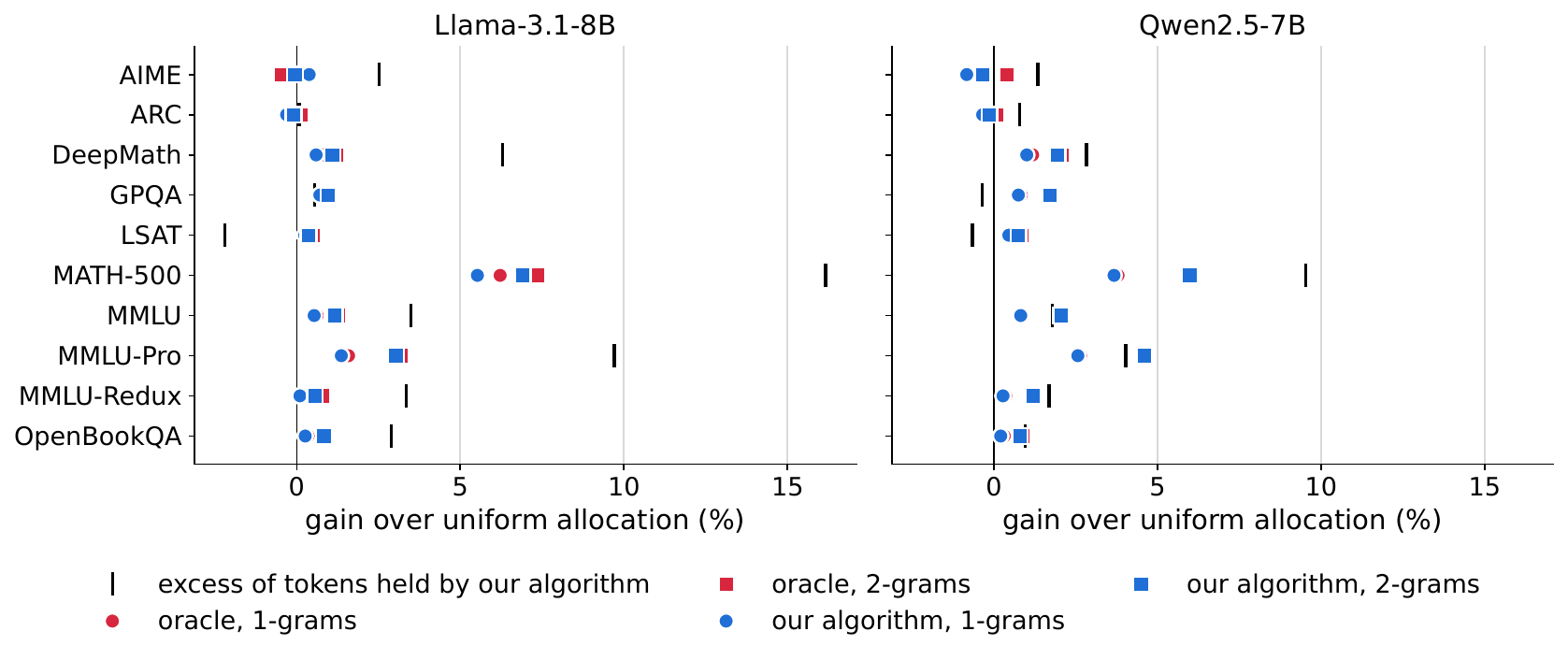}
\caption{Gain over uniform allocation in the pooled share of the pools' distinct
$n$-grams recovered, in percent, on all $20$ tasks, as the mean over $10$ runs. Left:
Llama-3.1-8B. Right: Qwen2.5-7B. Red is the oracle and blue is our algorithm. Circles are
unigrams and squares are bigrams. The black tick is the excess of tokens that the
reasoning paths allocated by our algorithm contain over those allocated by uniform
allocation, in percent.}
\label{fig:app-recovered-gain}
\end{figure}

\paragraph{What is plotted.}
\Cref{fig:app-recovered-gain} shows the last column of \Cref{fig:app-recovered1,fig:app-recovered2}
as a gain over uniform allocation, in percent, on all $20$ tasks. The left plot is
Llama-3.1-8B and the right plot is Qwen2.5-7B. Each line of a plot is one reasoning
problem. The gain is the pooled share of the adaptive method divided by the pooled share
of uniform allocation, minus one, computed in each run and averaged over the $10$ runs.
Red is the oracle and blue is our algorithm. A circle is the share of the unigrams and a
square is the share of the bigrams. The vertical line marks zero. The black tick is the
excess of tokens that the reasoning paths allocated by our algorithm contain over those
allocated by uniform allocation, in percent, at the same number of reasoning paths.

\paragraph{How to read it.}
A dot to the right of zero means that the adaptive method recovers more of the distinct
$n$-grams of the pools than uniform allocation at the same budget. The budget is counted
in reasoning paths, and the reasoning paths of the diverse prompts are longer on average.
Therefore, the adaptive methods hold more tokens than uniform allocation at the same
budget, which the black tick shows. A gain to the left of the black tick could come from
the longer reasoning paths alone, and a gain to the right of it cannot.

\paragraph{What it shows.}
The gain of our algorithm is $0.9\%$ on average for the unigrams and $1.7\%$ for the
bigrams. It is from $-0.8\%$ to $+5.5\%$ for the unigrams and from $-0.3\%$ to $+6.9\%$
for the bigrams. The gain of the oracle is $1.1\%$ and $1.8\%$ on average, from $-0.1\%$
to $+6.2\%$ and from $-0.5\%$ to $+7.4\%$. The largest gains are on MATH-500 with both
LLMs and on MMLU-Pro with Qwen2.5-7B. The reasoning paths allocated by our algorithm
contain $3.2\%$ more tokens than those allocated by uniform allocation on average, from
$-2.2\%$ to $+16.2\%$. The gain of our algorithm in unigrams is below its excess of tokens
in $16$ of $20$ tasks, and the gain in bigrams in $14$ of $20$ tasks. The gains of
the oracle and of our algorithm are close in every task.

\clearpage
\subsection{Allocated Reasoning Paths Against Diversity, per Prompt}
\label{app:fig-scatter}

\begin{figure}[p]
\centering
  {\small\textbf{(a) Oracle}}\par\vspace{2pt}
  \includegraphics[width=0.58\linewidth]{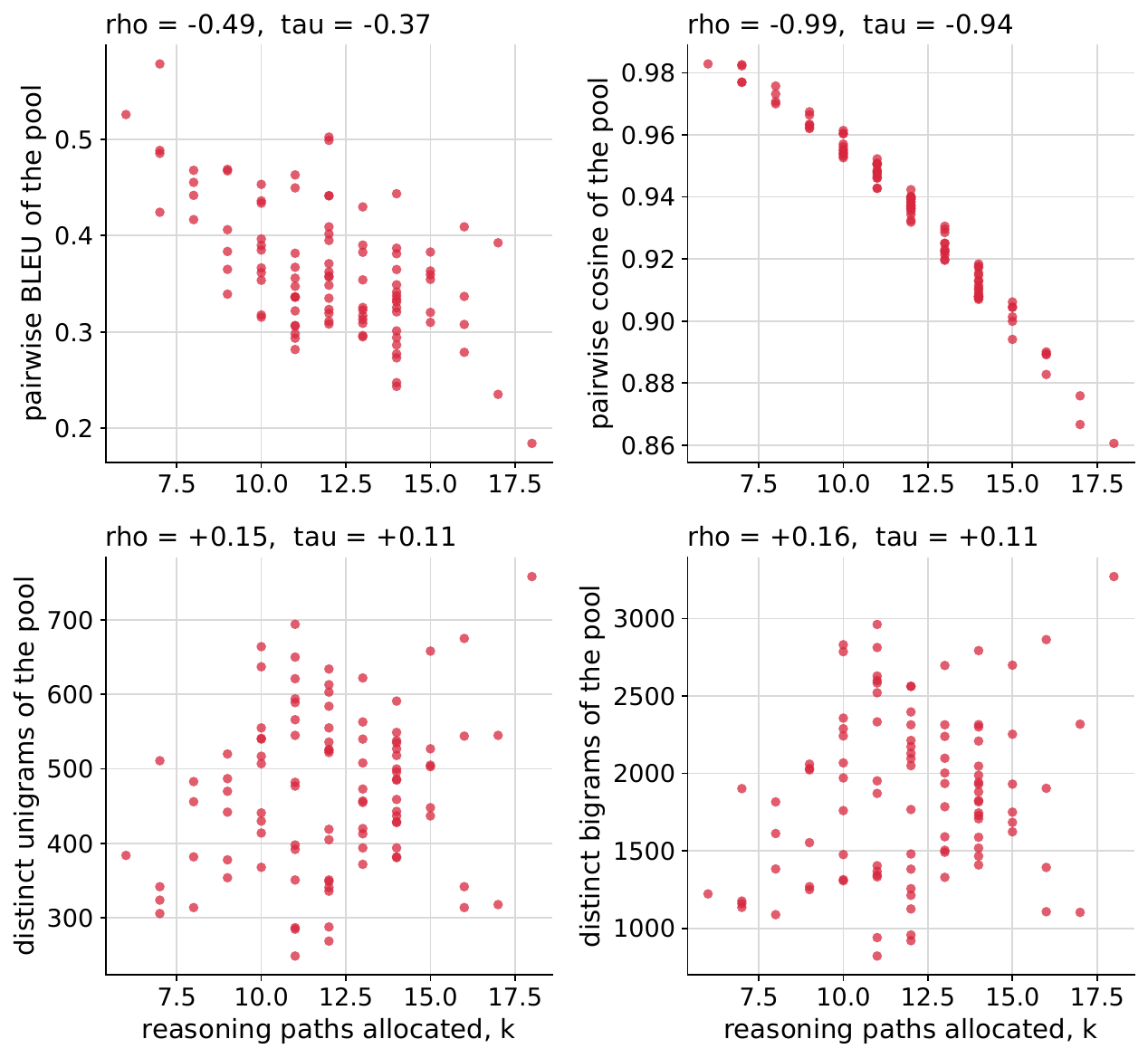}\par\vspace{8pt}
  {\small\textbf{(b) Our algorithm}}\par\vspace{2pt}
  \includegraphics[width=0.58\linewidth]{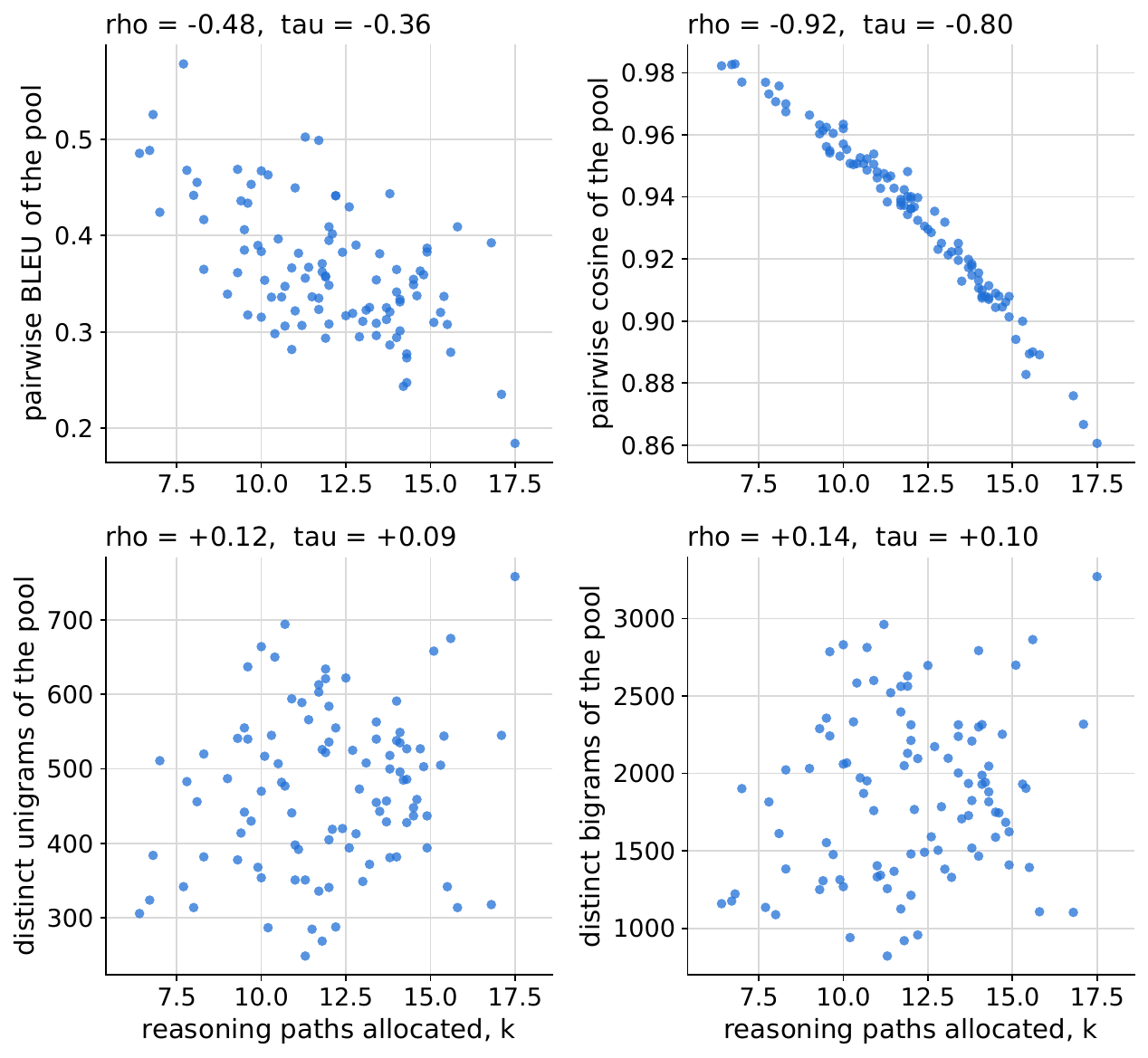}
\caption{Number of reasoning paths $k$ allocated by the adaptive method ($x$-axis, mean
over $10$ runs) against four measures of the prompt ($y$-axis), for the $100$ prompts of
ARC with Llama-3.1-8B. Each dot is one prompt, red for the oracle in panel (a) and blue
for our algorithm in panel (b). The measures are the mean pairwise BLEU, the mean pairwise
cosine similarity, the number of distinct unigrams and the number of distinct bigrams of
the pool. The title of each plot gives Spearman's
$\rho$ and Kendall's $\tau_b$, as the mean of the coefficients of the $10$ runs.}
\label{fig:app-scatter}
\end{figure}

\paragraph{What is plotted.}
\Cref{fig:app-scatter} shows the $100$ prompts of ARC with Llama-3.1-8B. Each dot is one
prompt. The $x$-axis of every plot is the number of reasoning paths $k$ that the adaptive
method allocated to the prompt, as the mean over $10$ runs. The $y$-axis is one of four
measures of the prompt. All of them are properties of the pool of $100$ reasoning paths
of the prompt (\Cref{app:exp-metrics}), and thus they are the same in all runs and do
not depend on the allocation.
\begin{itemize}
  \item \textbf{Pairwise BLEU of the pool} and \textbf{pairwise cosine of the pool.} The
    mean pairwise BLEU and the mean pairwise cosine similarity of the pool.
  \item \textbf{Distinct unigrams of the pool} and \textbf{distinct bigrams of the pool.}
    The number of distinct unigrams and the number of distinct bigrams in the pool.
\end{itemize}
The title of each plot gives Spearman's $\rho$ and Kendall's $\tau_b$ between $k$ and the
measure. They are computed over the $100$ prompts in each run and then averaged over the
$10$ runs. They are not computed from the averaged dots that are plotted.

\paragraph{How to read it.}
BLEU and cosine similarity measure similarity. A negative correlation means that the
method allocates more reasoning paths to prompts whose reasoning paths are less similar.
The number of distinct $n$-grams measures diversity. There, a positive correlation means
the same thing. Two plots need care. First, the mean pairwise cosine similarity of the
pool is one minus the variance that the oracle uses, and thus its correlation with $k$
of the oracle is close to $-1$ by construction. For our algorithm, the same correlation
measures how well the estimated variances recover the order of the prompts. Second, the
number of distinct $n$-grams of a pool also grows with the length of its reasoning
paths, and we do not control for the length.

\paragraph{What it shows.}
The oracle allocates $6$ to $18$ reasoning paths per prompt and our algorithm $6.4$ to
$17.5$ on average. The number of allocated reasoning paths is negatively correlated with
the mean pairwise BLEU of the pool, with $\rho = -0.49$ for the oracle and
$\rho = -0.48$ for our algorithm. Its correlation with the mean pairwise cosine
similarity of the pool is $\rho = -0.99$ for the oracle, by construction, and
$\rho = -0.92$ for our algorithm. Its correlation with the number of distinct $n$-grams
of the pool is weak and positive, with $\rho = 0.15$ and $0.16$ for the unigrams and
the bigrams for the oracle, and $\rho = 0.12$ and $0.14$ for our algorithm. For the
unigrams, this is the lowest correlation of our algorithm in the $20$ tasks
(\Cref{app:fig-corr}).

\clearpage
\subsection{Rank Correlations on All Tasks}
\label{app:fig-corr}

\begin{figure}[p]
\centering
  {\small\textbf{(a) Oracle}}\par\vspace{2pt}
  \includegraphics[width=0.8\linewidth]{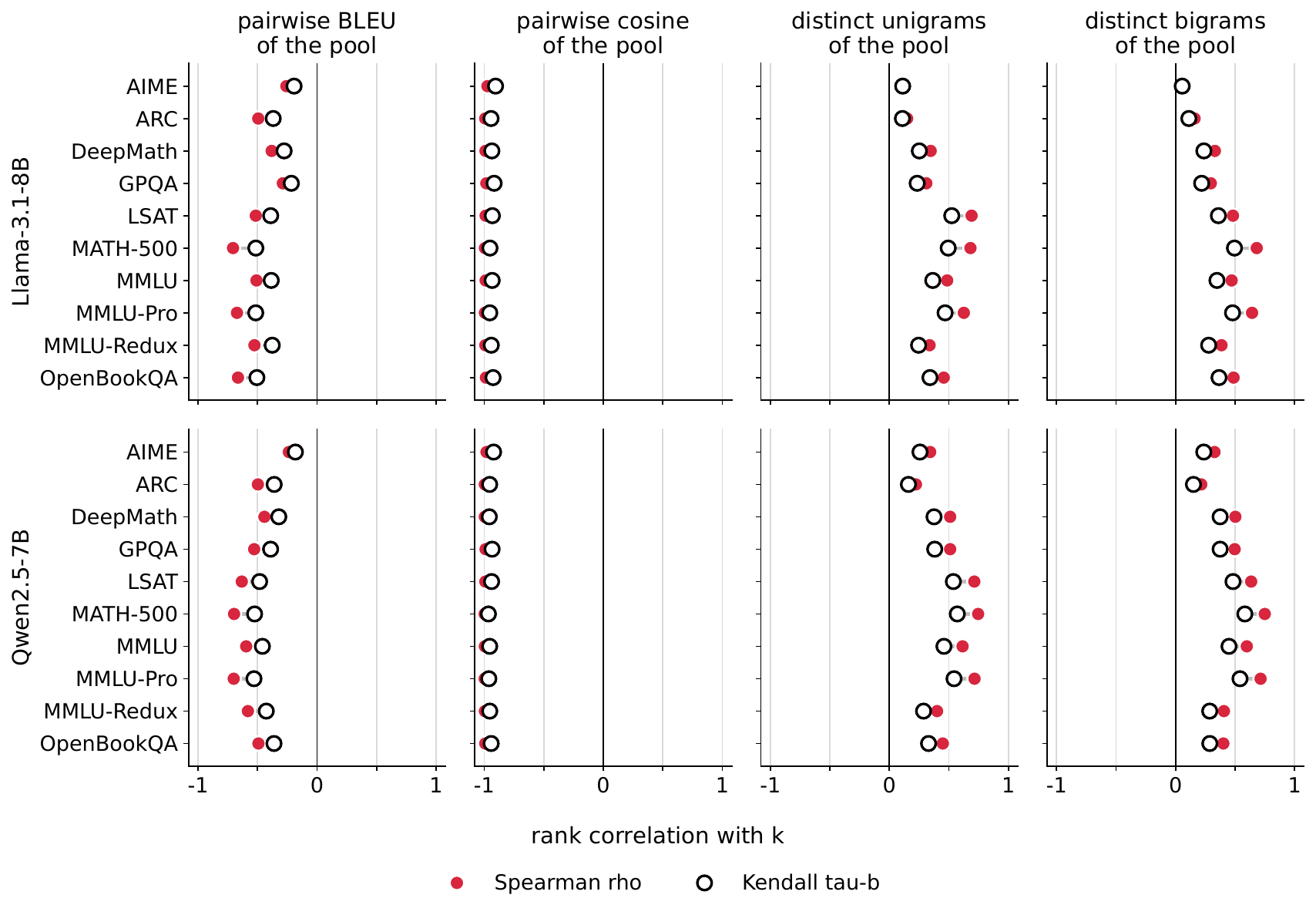}\par\vspace{8pt}
  {\small\textbf{(b) Our algorithm}}\par\vspace{2pt}
  \includegraphics[width=0.8\linewidth]{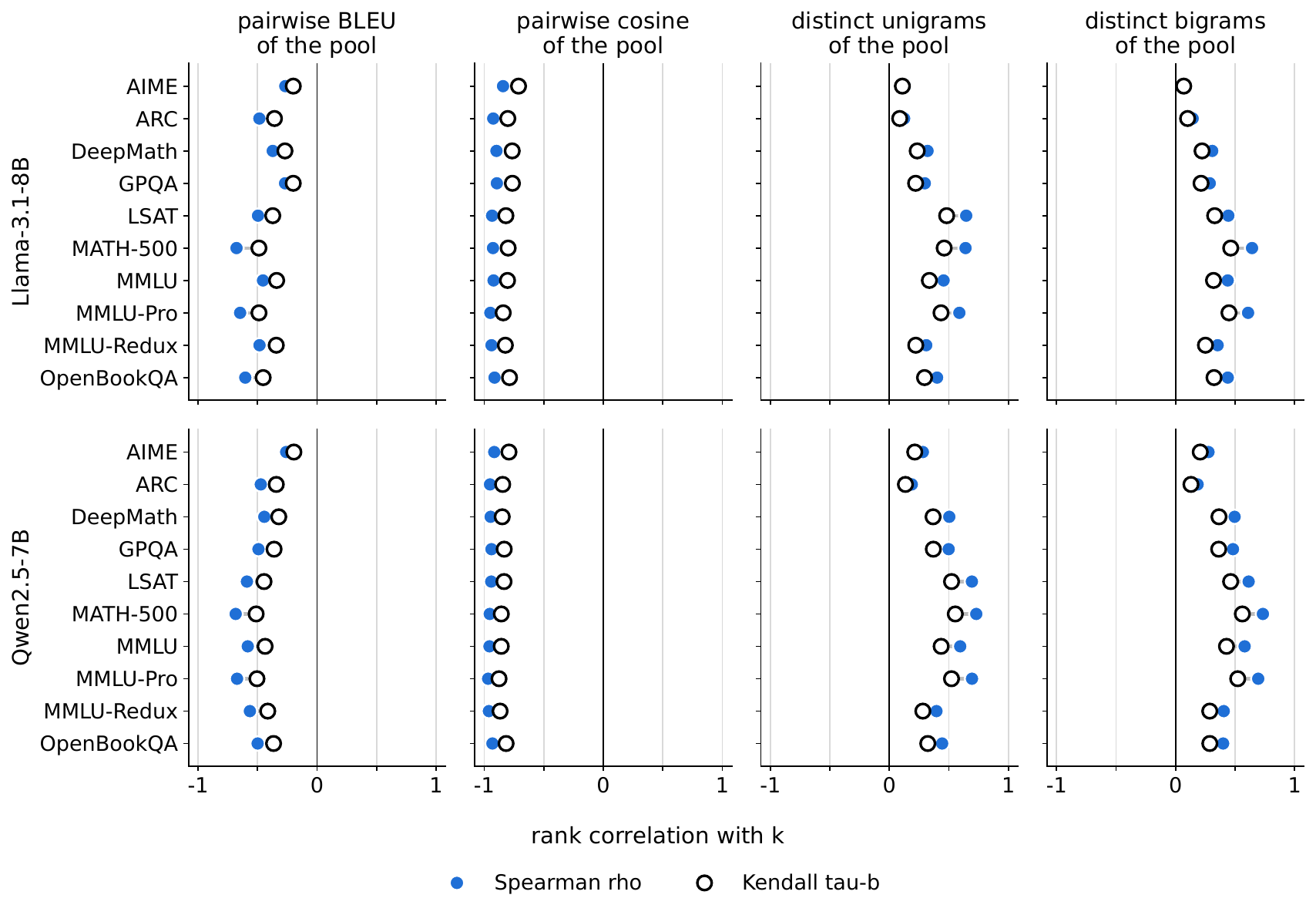}
\caption{Spearman's $\rho$ (filled dot, red for the oracle in panel (a) and blue for our
algorithm in panel (b)) and Kendall's $\tau_b$ (hollow dot) between the number of
reasoning paths $k$ allocated by the adaptive method and four measures of the prompt, on
all $20$ tasks, as the mean over $10$ runs. Upper row: Llama-3.1-8B. Lower row:
Qwen2.5-7B. Columns: the four measures of \Cref{fig:app-scatter}.}
\label{fig:app-corr}
\end{figure}

\paragraph{What is plotted.}
\Cref{fig:app-corr} shows the rank correlations of \Cref{fig:app-scatter} for all $20$
tasks. The upper row of plots is
Llama-3.1-8B and the lower row is Qwen2.5-7B. Each column is one of the four measures of
\Cref{app:fig-scatter}. Each line of a plot is one reasoning problem. The filled dot, red
in panel (a) and blue in panel (b), is Spearman's $\rho$ and the hollow dot is Kendall's
$\tau_b$ between the number of reasoning paths $k$ that the adaptive method allocated to a
prompt and the measure of that prompt. Each coefficient is computed over the prompts of
the task in one run and then averaged over the $10$ runs. The $x$-axis is the rank
correlation with $k$. It goes from $-1$ to $1$ and the vertical line marks zero.

\paragraph{How to read it.}
The signs are read as in \Cref{app:fig-scatter}. For the two similarity measures, dots to
the left of zero mean that the method allocates more reasoning paths to prompts with less
similar reasoning paths. For the number of distinct $n$-grams of the pool, dots to the
right of zero mean the same thing. The two cautions of \Cref{app:fig-scatter} apply here as well. Spearman's
$\rho$ and Kendall's $\tau_b$ measure the same relation on two scales, and $|\tau_b|$ is
usually smaller than $|\rho|$ on the same data.

\paragraph{What it shows.}
For the mean pairwise BLEU of the pool, $\rho$ is negative in all $20$ tasks for both
methods. It is between $-0.71$ and $-0.24$ for the oracle and between $-0.68$ and $-0.26$
for our algorithm. For the mean pairwise cosine similarity of the pool, $\rho$ is between
$-1.00$ and $-0.97$ for the oracle, by construction, and between $-0.97$ and $-0.84$ for
our algorithm. For the number of distinct unigrams and bigrams of the pool, $\rho$ is
positive in all $20$ tasks for both methods. For the unigrams, it is $0.47$ on
average for the oracle, between $0.13$ and $0.75$, and $0.45$ for our algorithm, between
$0.12$ and $0.73$. For the bigrams, it is $0.45$ on average for the oracle, between
$0.07$ and $0.75$, and $0.43$ for our algorithm, between $0.08$ and $0.73$. Kendall's $\tau_b$ has the same sign as Spearman's $\rho$ in every task, for
every measure and both methods.

\end{document}